\pdfoutput=1

\documentclass[10pt,twocolumn,letterpaper]{article}

\def\withsuppl{1}

\usepackage[pagenumbers]{cvpr}

\usepackage{booktabs}
\usepackage{multirow}
\usepackage{adjustbox}
\usepackage{cuted}

\usepackage{xspace}
\usepackage{bbding}
\newcommand{\intern}{\textsuperscript{\ensuremath{*}}}
\newcommand{\projectlead}{\textsuperscript{\ensuremath{\dagger}}}
\newcommand{\corrauth}{\,{\Envelope}\,}
\makeatletter
\newcommand{\blfootnote}[1]{%
  \begingroup
  \renewcommand\thefootnote{}%
  \renewcommand\@makefntext[1]{\noindent ##1}%
  \begin{NoHyper}\footnotetext{#1}\end{NoHyper}%
  \endgroup
}
\makeatother
\newcommand{\method}{RnV\xspace}
\newcommand{\paperTitle}{Reconstruct and Verify: One-Step Diffusion for High-Fidelity Makeup Transfer}
\newcommand{\sdi}{SDI\xspace}
\newcommand{\Lsdi}{\ensuremath{\mathcal{L}_{\mathrm{sdi}}}}
\newcommand{\lambdasdi}{\ensuremath{\lambda_{\mathrm{sdi}}}}

\providecommand{\resultph}{--}
\providecommand{\MetricUp}{\ensuremath{\uparrow}}
\providecommand{\MetricDown}{\ensuremath{\downarrow}}
\providecommand{\MSimG}{\ensuremath{\mathrm{MSim}^{\mathrm{G}}}}
\providecommand{\MSimQ}{\ensuremath{\mathrm{MSim}^{\mathrm{Q}}}}
\providecommand{\IDSimG}{\ensuremath{\mathrm{IDSim}^{\mathrm{G}}}}
\providecommand{\IDSimQ}{\ensuremath{\mathrm{IDSim}^{\mathrm{Q}}}}

\definecolor{cvprblue}{rgb}{0.21,0.49,0.74}
\usepackage[pagebackref,breaklinks,colorlinks,allcolors=cvprblue]{hyperref}

\def\confName{CVPR}
\def\confYear{2027}

\title{\paperTitle}

\author{
Bo Wei$^{1}$\intern\quad
Xianhui Lin$^{2}$\projectlead\quad
Yi Dong$^{2}$\quad
Xing Liu$^{2}$\quad
Hong Gu$^{2}$\\
Xiaoming Li$^{3}$\quad
Xiaopeng Hong$^{1}$\quad
Wangmeng Zuo$^{1}$\corrauth\\[0.35em]
$^{1}$Harbin Institute of Technology\\
$^{2}$vivo BlueImage Lab, vivo Mobile Communication Co., Ltd\\
$^{3}$Nanjing University\\[0.2em]
{\tt\small csbowei@gmail.com, xhlin129@gmail.com, wmzuo@hit.edu.cn}\\[0.2em]
{\small\href{https://csbowei.github.io/RnV}{\textcolor[RGB]{255, 26, 145}{https://csbowei.github.io/RnV}}}
}

\begin{document}
\makeatletter\g@addto@macro\@maketitle{\vspace*{-0.8em}}\makeatother
\maketitle
\vspace{-1.8em}
\begin{strip}
\centering
\captionsetup{type=figure,hypcap=false}
\includegraphics[width=\textwidth]{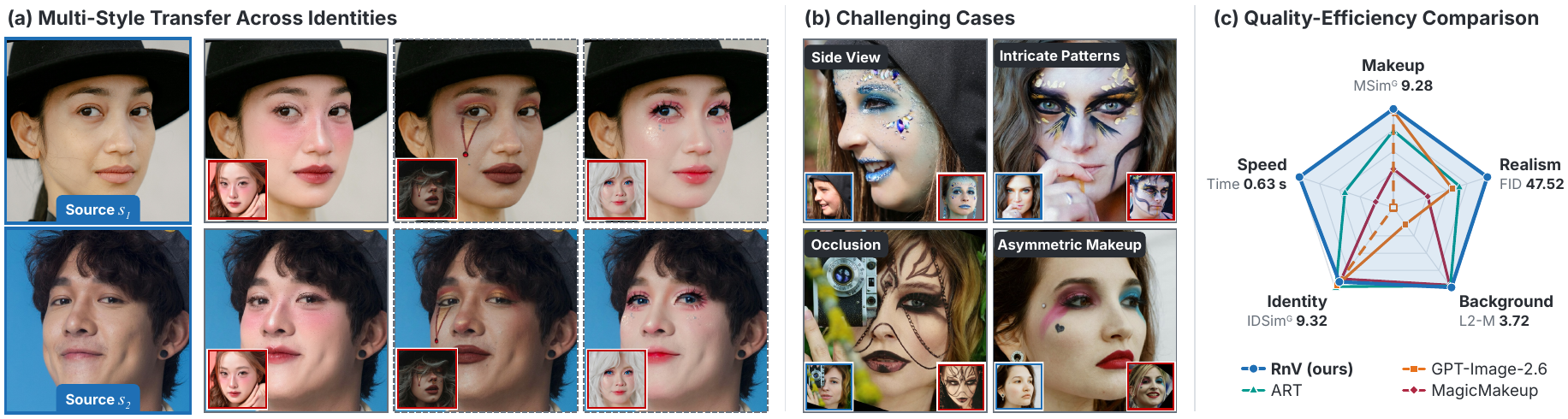}
\captionof{figure}{\textbf{One-step makeup transfer with \method.} (a) \method transfers diverse reference styles (red insets) across source identities ($s_1,s_2$) in a single forward pass (1 NFE). (b) \method handles side views, intricate patterns, object occlusions, and asymmetric makeup while preserving source identity and background (blue/red insets: source/reference). (c) Across four benchmarks, \method achieves a favorable quality--efficiency trade-off in \textbf{0.63\,s} at $512^2$, running \textbf{8.6--18.1$\times$ faster} than diffusion-based makeup transfer methods at the same resolution.}
\label{fig:teaser}
\end{strip}
\iftoggle{cvprfinal}{%
  \blfootnote{\noindent$^*$Work done during an internship at vivo BlueImage Lab.\par\noindent$^\dagger$Project lead.\quad {\Envelope}\,Corresponding author.}%
}{}
\begin{abstract}
Makeup transfer aims to render a reference portrait's makeup onto a source face while preserving source identity, pose, expression, and background. Without paired ground truth, existing diffusion methods mainly rely on synthetic paired targets that cap fidelity. Supervising with unpaired real portraits instead poses a conflict: learning makeup from the reference invites identity drift, whereas pulling outputs toward the bare-faced source suppresses makeup changes. Yet makeup and identity play asymmetric roles: cosmetic details demand continuous optimization, whereas source identity defines a makeup-invariant boundary requiring intervention only when violated. We present \method, a one-step diffusion framework that predicts the transferred portrait from pure noise and supervises it directly via asymmetric reconstruction and verification. Reference reconstruction uses this output as the makeup condition to recover the real reference from its de-makeup version, continuously refining colors, textures, and local patterns. For identity verification, our Selective De-Makeup Identity (\sdi) constraint measures source identity similarity after removing output makeup that would otherwise be mistaken for identity drift, penalizing only samples below a tolerance threshold and leaving reconstruction free once identity holds. Across four benchmarks and a user study, \method achieves state-of-the-art makeup fidelity and high visual quality while preserving source identity and background, running in 0.63\,s at $512^2$ (8.6--18.1$\times$ faster than diffusion-based makeup transfer methods at the same resolution).
\end{abstract}

\section{Introduction}
\label{sec:intro}

Makeup transfer aims to render the makeup of a reference portrait naturally onto a source person's face while preserving the source identity, pose, expression, and background. High-quality transfer must not only reproduce global color tones such as lipstick and eyeshadow, but also faithfully transfer position-sensitive, texture-rich local details including glitter, face paint, and decorative stickers. Such capability supports broad applications in virtual try-on, portrait editing, makeup design, and film post-production~\cite{guo2009digital,li2018beautygan,jiang2020psgan,liu2021psgan++,10.1007/978-3-032-37026-6_14}. However, for an arbitrary source--reference pair, a ground-truth photograph of the source person wearing the reference makeup is unavailable. This absence of paired targets prevents direct regression to the ideal output and poses a fundamental challenge for high-fidelity makeup transfer.

High-fidelity transfer requires two complementary properties: \textbf{(i) makeup sufficiency}, reproducing the reference's instance-specific colors, textures, and local patterns rather than coarse style tones; and \textbf{(ii) identity consistency}, retaining the source person's identity under substantial cosmetic changes without drifting toward the reference. Without paired ground truth, existing paradigms struggle to satisfy both: unpaired distribution alignment~\cite{li2018beautygan,jiang2020psgan,liu2021psgan++,yang2022elegant} and self-reconstruction or disentanglement~\cite{chen2019beautyglow,sun2024shmt} provide only indirect makeup supervision for cross-identity outputs; synthetic paired targets~\cite{zhang2025stablemakeup,zhu2025flux,Gao_2026_CVPR,wang2026magicmakeup} bound fidelity by synthesis quality and risk identity shifts; and cycle-based reconstruction~\cite{chang2018pairedcyclegan,gu2019ladn,sun2022ssat,sun2024content,10.1007/978-3-032-37026-6_14} closes the loop on real portraits, yet anchors every output to the source's appearance, so preserving identity comes at the cost of makeup.

This trade-off reflects a conflict in supervising directly with the two real portraits: pursuing makeup sufficiency via the reference pulls identity toward the reference person, whereas pursuing identity consistency via the bare-faced source suppresses makeup changes. We identify three requirements for effective training supervision. First, \textbf{the two inputs call for asymmetric optimization}: as the sole real observation of target cosmetics, the reference portrait should continuously drive fine-detail learning, whereas the bare-faced source defines an identity boundary rather than a target appearance. Once identity holds, pulling the output closer to the source yields no identity gain and only erases makeup, making identity preservation an on-demand constraint rather than a competing objective. Second, \textbf{identity verification should be decoupled from cosmetics}: makeup alters the facial cues on which face recognition relies~\cite{dantcheva2012can,6587752,chen2017spoofing}, so directly comparing a made-up output with the bare-faced source conflates valid cosmetic changes with identity drift. Third, \textbf{both supervision signals should act directly on the final inference output}: optimizing an intermediate proxy estimated from a noised state~\cite{10.1007/978-3-032-37026-6_14} detaches training supervision from test-time generation.

\looseness=-1 We propose \method, a one-step diffusion framework that predicts the transferred portrait from pure noise and applies asymmetric supervision directly to this inference output. Following real-reference reconstruction~\cite{chang2018pairedcyclegan,10.1007/978-3-032-37026-6_14}, \method uses this output as the makeup condition to recover the real reference from its de-makeup version, continuously refining colors, textures, and local patterns. Meanwhile, our Selective De-Makeup Identity (\sdi) constraint removes output makeup with a frozen remover before comparing identity features with the source and penalizes only samples below a tolerance threshold, correcting identity drift without suppressing makeup changes. Requiring no synthetic transfer targets, \method also enables online source--reference pairing during training.

\looseness=-1 Experiments on MT~\cite{li2018beautygan}, MT-Wild~\cite{jiang2020psgan,liu2021psgan++}, LADN~\cite{gu2019ladn}, and MF2K~\cite{10.1007/978-3-032-37026-6_14} demonstrate that \method achieves state-of-the-art makeup fidelity and high visual quality while preserving source identity and background (\cref{fig:teaser}) in a single forward pass of its diffusion Transformer, running in 0.63\,s at $512^2$ (8.6--18.1$\times$ faster than diffusion-based makeup transfer methods at the same resolution). Our main contributions are summarized as follows:
\begin{itemize}
    \item We propose \method, a one-step framework unifying real-reference reconstruction and source-identity constraints directly on the portrait predicted from pure noise, aligning training with inference without synthetic transfer targets while enabling online source--reference pairing.
    \item We introduce the Selective De-Makeup Identity (\sdi) constraint, decoupling identity verification from cosmetics via makeup removal and sample-wise thresholding.
    \item Extensive experiments across four benchmarks demonstrate state-of-the-art makeup fidelity and faithful identity preservation with an 8.6--18.1$\times$ speedup over diffusion-based makeup transfer methods at the same resolution.
\end{itemize}

\section{Related Work}
\label{sec:related}

\begin{figure}[t]
\centering
\includegraphics[width=\columnwidth]{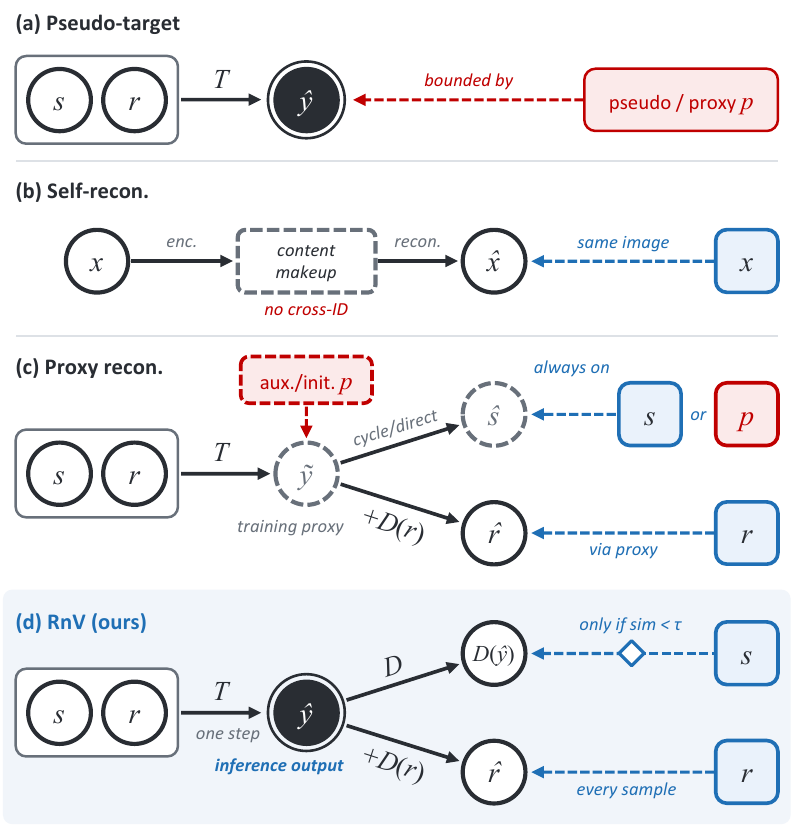}
\caption{Training supervision paradigms for makeup transfer. (a) Pseudo-target regression is bounded by proxy targets $p$. (b) Self-reconstruction verifies single-image recovery without supervising cross-identity outputs. (c) Cycle and proxy reconstruction recover the reference $r$ via re-encoded images or noised proxies $\tilde{y}$, with always-on identity anchoring to the source $s$ or $p$. (d) \method directly supervises the one-step inference output $\hat{y}$ via reference reconstruction on every sample and a de-makeup identity constraint active only when $\mathrm{sim}<\tau$.}
\label{fig:supervision_paradigms}
\end{figure}

\subsection{Pseudo-Target Supervision}
Without paired ground truth, early methods construct pseudo-targets (\cref{fig:supervision_paradigms}(a)) via region-wise histogram matching~\cite{jiang2020psgan,liu2021psgan++}, dense keypoint correspondence~\cite{liu2021psgan++}, thin-plate-spline warping~\cite{wan2022facial}, or combined histogram matching and warping~\cite{yang2022elegant}.

Recent diffusion and flow methods rely mainly on synthetic paired targets. StableMakeup, EvoMakeup, FLUX-Makeup, and FRAM synthesize makeup/non-makeup pairs via image editors to train multi-step models with detail encoders, dual-image conditioning, or region-aware features~\cite{zhang2025stablemakeup,wu2025evomakeup,zhu2025flux,Gao_2026_CVPR}. MagicMakeup pairs real makeup targets with synthetic de-makeup sources and warped references~\cite{wang2026magicmakeup}, while RealBeauty applies reinforcement learning on real images after synthetic pretraining~\cite{yu2026synthetic}. Synthesized pairs offer direct regression targets but cap fidelity by synthesis artifacts and identity shifts, and multi-step sampling is costly. MAD avoids synthetic pairs by training a domain-conditioned diffusion model on unpaired real images, but starts multi-step sampling from a noised blend of the source and a warped reference~\cite{ruan2025mad}. Recent one-step attempts still depend on proxy targets and structured starting states: MakeupDiffuse denoises in one step from a teacher-generated draft~\cite{lu2025makeupdiffuse}, while BeautyDiffusion edits semantic vectors on noised source latents under histogram- and warping-based pseudo-targets~\cite{he2025beautydiffusion}.

\subsection{Reconstruction-Based Supervision}
Another line derives supervision by disentangling and reconstructing real inputs. CycleGAN regularizes unpaired translation via source recovery~\cite{zhu2017unpaired,parmar2024onestepimagetranslationtexttoimage}. In makeup transfer, BeautyGlow recombines latent content and makeup factors in an invertible network~\cite{chen2019beautyglow}, while SHMT disentangles 3D content, texture, and makeup conditions from a single portrait for self-reconstruction~\cite{sun2024shmt} (\cref{fig:supervision_paradigms}(b)). However, these objectives constrain recovered inputs or latent factors, not the image-level makeup details of cross-identity outputs.

Closing the loop on the real reference image turns makeup preservation into an optimizable reconstruction error (\cref{fig:supervision_paradigms}(c)). BeautyGAN, LADN, and SSAT re-encode generated images in a dual-output cycle to recover both real inputs~\cite{li2018beautygan,gu2019ladn,sun2022ssat}; PairedCycleGAN reapplies the transferred output onto a de-makeup reference to reconstruct the real reference~\cite{chang2018pairedcyclegan}; and CSD-MT combines low-frequency output tones with high-frequency details taken directly from the reference~\cite{sun2024content}, leaving high-frequency output makeup unsupervised by this cycle. In diffusion Transformers, ART backpropagates real-reference reconstruction through a one-step training proxy estimated from a noised state after pseudo-target initialization~\cite{10.1007/978-3-032-37026-6_14}. \method instead applies real-reference reconstruction directly to its one-step inference output $\hat{y}$, predicted from pure noise without synthetic initialization (\cref{fig:supervision_paradigms}(d)).

\subsection{Identity Preservation under Makeup Variations}
Existing methods preserve source identity through perceptual losses, source-recovery cycles, or stage-1 proxy anchoring~\cite{li2018beautygan,chang2018pairedcyclegan,10.1007/978-3-032-37026-6_14}, restrict reference attribute leakage via structural conditioning, spatial alignment, or regional control~\cite{jiang2020psgan,liu2021psgan++,zhang2025stablemakeup,zhu2025flux,Gao_2026_CVPR,wang2026magicmakeup}, or directly penalize face-recognition distances~\cite{DBLP:conf/ijcai/HuangZYXSWZ20} and optimize identity rewards~\cite{yu2026synthetic} on the transferred output (\cref{fig:supervision_paradigms}(c), top).

Face-recognition studies show that cosmetics alter facial appearance features and lower genuine cross-makeup matching scores~\cite{dantcheva2012can,6587752,chen2017spoofing}, motivating makeup-invariant verification~\cite{li2018anti}. Similarly, faithful cosmetic transfer lowers raw feature similarity between the transferred portrait and the non-makeup source~\cite{wang2026magicmakeup,10.1007/978-3-032-37026-6_14}. Pulling raw features of the transferred output toward the source therefore penalizes heavy makeup, while continuously maximizing similarity across all samples leaves less room for fine cosmetic details. \method instead evaluates identity similarity after makeup removal and intervenes via a sample-wise threshold only when identity drift occurs (\cref{fig:supervision_paradigms}(d), top).

\section{Method}
\label{sec:method}

\subsection{Formulation and Asymmetric Supervision}
\label{sec:formulation}

Given a non-makeup source image $s$ and a makeup reference image $r$, reference-based makeup transfer aims to learn a mapping $\hat{y}=T_\theta(s,r)$ that reproduces the makeup of $r$ while preserving the identity, pose, expression, and background of $s$. Because the ideal ground-truth target $y^\star$ is unobservable for arbitrary cross-identity pairs, $T_\theta$ cannot be trained via direct paired regression on $(s,r,y^\star)$. Instead, we examine how complementary supervision can be constructed directly from the observable real inputs $(s,r)$.

\paragraph{Makeup supervision from $r$ and its degenerate solution.}
The reference image $r$ provides the sole real observation of the target makeup on a human face. Let $D$ denote a frozen pretrained makeup remover that strips cosmetics from a portrait to recover its bare-faced appearance. If a candidate transfer output $\hat{y}$ retains the complete makeup information of $r$, reapplying $\hat{y}$ as the makeup condition onto the de-makeup reference portrait $D(r)$ should reconstruct the real reference image~\cite{chang2018pairedcyclegan,10.1007/978-3-032-37026-6_14}:
\begin{equation}
\hat{r}=T_\theta(D(r),\hat{y})\approx r.
\label{eq:reference_reconstruction}
\end{equation}
Since $D(r)$ contains no reference cosmetics, minimizing the reference reconstruction loss $\mathcal{L}_{\mathrm{rec}}(\hat{r},r)$ in \eqref{eq:rec_loss} compels $\hat{y}$ to preserve the colors, textures, and local patterns of $r$. However, \eqref{eq:reference_reconstruction} places no constraint on the person depicted in $\hat{y}$: whenever $T_\theta(D(r),r)\approx r$, copying the reference portrait ($\hat{y}=r$) trivially minimizes reconstruction error while losing the source identity (\cref{sec:exp_ablation}).

\begin{figure*}[t]
\centering
\includegraphics[width=\textwidth]{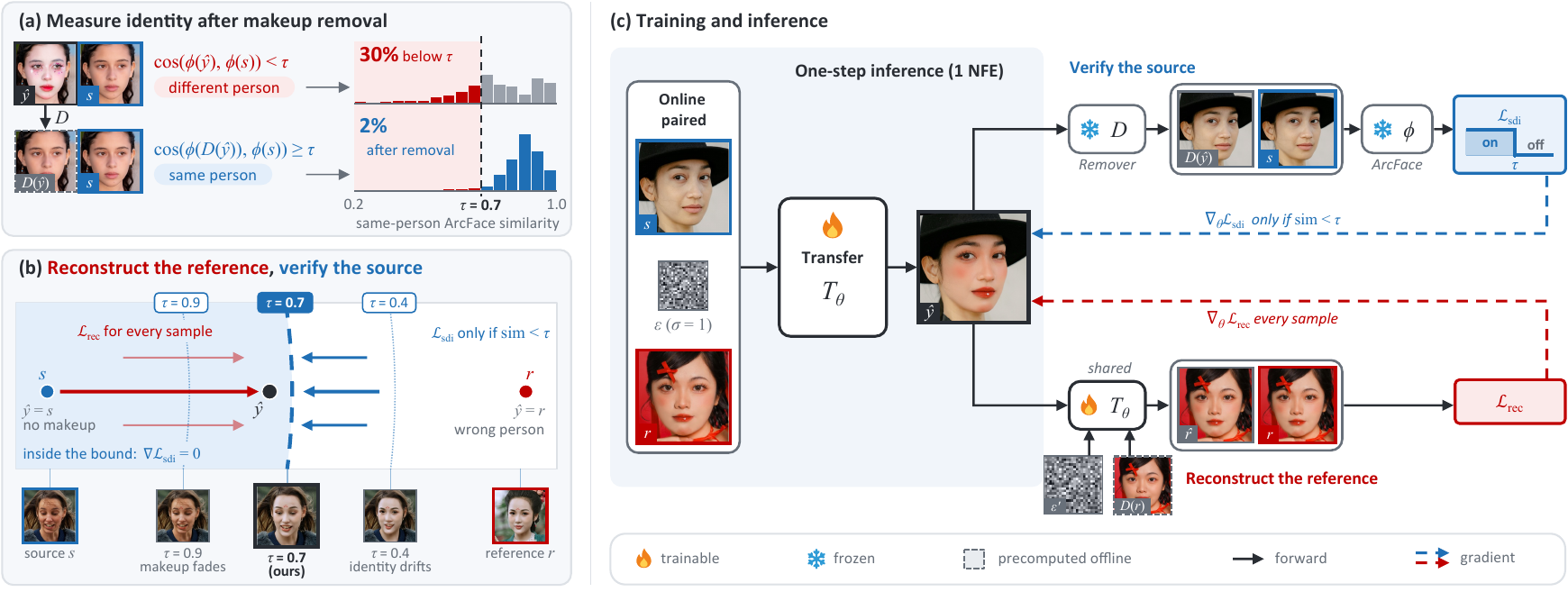}
\caption{\looseness=-1 \textbf{Overview of \method.}
Makeup transfer has no ground-truth output, so \method supervises its one-step output $\hat{y}$ with the two real inputs alone: $\hat{y}$ must \emph{reconstruct} the reference $r$ and be \emph{verified} as the source person $s$.
\textbf{(a)}~Makeup alone misleads face recognition: raw ArcFace similarity falls below $\tau=0.7$ for 30\% of identity-preserving outputs, whereas removing makeup first with a frozen remover $D$ leaves only 2\% falsely rejected.
\textbf{(b)}~The two losses are asymmetric: $\mathcal{L}_{\mathrm{rec}}$ pulls every output toward $r$, while $\Lsdi$ pushes back only if $\mathrm{sim}(\hat{y},s)<\tau$ and vanishes inside the identity boundary. This excludes both degenerate solutions, $\hat{y}=r$ (wrong person) and $\hat{y}=s$ (no makeup), and leaves $\mathcal{L}_{\mathrm{rec}}$ free to refine makeup.
\textbf{(c)}~\emph{Training matches inference}: from pure noise $\epsilon$ ($\sigma=1$), $T_\theta$ predicts $\hat{y}$ in 1 NFE, exactly as at test time. The shared $T_\theta$ must then recover $r$ from its de-makeup version $D(r)$ using $\hat{y}$ as the only makeup source ($\mathcal{L}_{\mathrm{rec}}$), while frozen $D$ and $\phi$ verify $\hat{y}$ against $s$ ($\Lsdi$). Both losses therefore backpropagate into the delivered image itself, with no noised proxy or synthetic transfer targets.}
\label{fig:framework}
\end{figure*}

\paragraph{Identity boundary from $s$ and constrained optimization.}
Excluding the reference-copying solution $\hat{y}=r$ requires anchoring the identity of $\hat{y}$ to the source $s$, yet pulling $\hat{y}$ indiscriminately toward $s$ invites the opposite degenerate solution: returning the unedited source ($\hat{y}=s$) without transferring any makeup. The two requirements differ in optimality structure: reproducing fine reference cosmetics requires continuously minimizing $\mathcal{L}_{\mathrm{rec}}(\hat{r},r)$ to refine colors, textures, and local patterns, whereas preserving source identity defines a feasible region. Once $\hat{y}$ retains source identity, pushing $\hat{y}$ closer to $s$ yields no identity gain and only suppresses makeup changes. Rather than trading off symmetric competing losses, we formulate unpaired makeup transfer as a constrained optimization problem:
\begin{equation}
\begin{aligned}
\min_\theta\ \ &\mathbb{E}_{(s,r)}\!\left[\mathcal{L}_{\mathrm{rec}}\!\left(T_\theta(D(r),\hat{y}),\,r\right)\right] \\
\text{s.t.}\ \ &\mathrm{sim}(\hat{y},s)\geq\tau,\quad \hat{y}=T_\theta(s,r),
\end{aligned}
\label{eq:constrained_problem}
\end{equation}
where $\mathrm{sim}(\hat{y},s)$ denotes makeup-decoupled identity similarity (\cref{sec:selective_sdi}) and $\tau$ is a global identity tolerance threshold enforced per sample. \Cref{fig:framework} overviews how \method instantiates \eqref{eq:constrained_problem} directly on a one-step generator (\cref{sec:single_step_rec,sec:selective_sdi,sec:training_inference}).

\subsection{One-Step Generation and Reconstruction}
\label{sec:single_step_rec}

\paragraph{Endpoint parameterization and one-step output.}
We build $T_\theta$ upon a pretrained latent image-editing diffusion Transformer~\cite{qwenimage21} with VAE encoder $\mathrm{Enc}$ and decoder $\mathrm{Dec}$. Under rectified flow matching~\cite{lipman2022flow,liu2022flow}, a target latent $z$ and standard Gaussian noise $\epsilon\sim\mathcal{N}(0,I)$ are linearly interpolated as $z_\sigma=(1-\sigma)z+\sigma\epsilon$ for $\sigma\in[0,1]$. Conditioned on $(s,r)$, a velocity network $v_\theta(z_\sigma,\sigma;s,r)$ predicts $\epsilon-z$, implying the clean-latent estimate $z_\sigma-\sigma v_\theta(z_\sigma,\sigma;s,r)$. Integrating $v_\theta$ over dozens of steps makes end-to-end image-space backpropagation prohibitive, whereas supervising a one-step estimate from a noised state ($\sigma<1$)~\cite{10.1007/978-3-032-37026-6_14} detaches training from pure-noise inference.

Sampling $\epsilon\sim\mathcal{N}(0,I)$, \method therefore evaluates the endpoint predictor directly at pure noise ($\sigma=1$) to generate the final transferred portrait $\hat{y}$ in one step:
\begin{equation}
\hat{z}_y=\epsilon-v_\theta(\epsilon,1;s,r),\quad
\hat{y}=T_\theta(s,r)=\mathrm{Dec}(\hat{z}_y),
\label{eq:single_step_output}
\end{equation}
where $\hat{z}_y$ is the predicted transfer latent. Both $s$ and $r$ enter $v_\theta$ as clean condition tokens that jointly specify the target portrait. Across all attention layers, $v_\theta$ retains structure, identity, and background from $s$ and attends to matching cosmetic regions in $r$ (\cref{sec:suppl_attention_sec}), predicting $\hat{z}_y$ in one forward pass. Keeping the decoded RGB portrait $\hat{y}$ end-to-end differentiable directly optimizes the deployed one-step mapping (\cref{sec:exp_ablation}).

\paragraph{One-step real-reference reconstruction.}
To instantiate the makeup objective in \eqref{eq:constrained_problem}, we sample independent noise $\epsilon'\sim\mathcal{N}(0,I)$ and apply the shared network $v_\theta$ a second time at $\sigma=1$. We pass the precomputed de-makeup portrait $D(r)$ as the bare-faced input and $\hat{y}$ as the makeup condition without detaching gradients:
\begin{equation}
\hat{z}_r = \epsilon'-v_\theta(\epsilon',1;D(r),\hat{y}), \quad
\hat{r} = T_\theta(D(r),\hat{y})=\mathrm{Dec}(\hat{z}_r),
\label{eq:reconstruction_latent}
\end{equation}
where $\hat{z}_r$ and $\hat{r}$ denote the reconstructed reference latent and image. With $z_r=\mathrm{Enc}(r)$ denoting the real reference latent, we define the reference reconstruction loss as
\begin{equation}
\mathcal{L}_{\mathrm{rec}}
=\left\|\hat{z}_r-z_r\right\|_2^2
+\lambda_{\mathrm{lp}}\,\mathrm{LPIPS}\!\left(\hat{r},\,r\right),
\label{eq:rec_loss}
\end{equation}
where $\lambda_{\mathrm{lp}}$ weights LPIPS~\cite{zhang2018unreasonable}. By \eqref{eq:reconstruction_latent}, $\|\hat{z}_r-z_r\|_2^2=\|v_\theta(\epsilon',1;D(r),\hat{y})-(\epsilon'-z_r)\|_2^2$ matches the flow-matching velocity loss at $\sigma=1$, anchoring global color and structure while LPIPS supervises fine textures and local patterns, penalizing makeup details omitted in $\hat{y}$.

\subsection{Selective De-Makeup Identity Constraint}
\label{sec:selective_sdi}

To enforce the identity boundary in \eqref{eq:constrained_problem} under substantial makeup variations, we propose the Selective De-Makeup Identity (\sdi) constraint. Using a frozen pretrained face-recognition encoder $\phi$ (ArcFace~\cite{deng2019arcface}) with $\ell_2$-normalized embeddings, \sdi decouples makeup optimization from identity preservation through two designs.

\paragraph{Identity evaluation after makeup removal.}
Directly measuring cosine similarity between $\phi(\hat{y})$ and $\phi(s)$ conflates genuine identity drift toward $r$ with legitimate appearance changes induced by heavy eyeshadow, contouring, or face paint (\cref{fig:framework}(a)); penalizing the latter directly counteracts $\mathcal{L}_{\mathrm{rec}}$. To isolate facial identity from target cosmetics, we pass $\hat{y}$ through the frozen makeup remover $D$ before comparing with the non-makeup source $s$:
\begin{equation}
\mathrm{sim}(\hat{y},s)=\cos\!\left(\phi(D(\hat{y})),\,\phi(s)\right).
\label{eq:identity_similarity}
\end{equation}
When $\hat{y}$ preserves the source identity, $D(\hat{y})$ and $s$ depict two bare-faced views of the same person; when $\hat{y}$ drifts toward $r$, $D(\hat{y})$ exposes the altered underlying identity.

\paragraph{Sample-wise selective activation.}
Even for two bare-faced portraits of the same individual, subtle removal residuals, illumination shifts, and generation variations keep $\mathrm{sim}(\hat{y},s)$ strictly below $1$. Minimizing a continuous distance such as $1-\mathrm{sim}(\hat{y},s)$ across all samples therefore pressures the generator to eliminate residual differences even after identity is preserved. Attenuating makeup in $\hat{y}$ is the easiest way to shrink the residuals left in $D(\hat{y})$, so outputs collapse toward $\hat{y}=s$ (\cref{sec:exp_ablation}). Following \eqref{eq:constrained_problem}, we penalize only constraint violations via a sample-wise hinge loss:
\begin{equation}
\Lsdi=\max\!\left(0,\,\tau-\mathrm{sim}(\hat{y},s)\right).
\label{eq:sdi_loss}
\end{equation}
When $\mathrm{sim}(\hat{y},s)<\tau$, $\Lsdi$ backpropagates nonzero gradients through frozen $\phi$ and $D$ to pull $\hat{y}$ back within the identity boundary; once $\mathrm{sim}(\hat{y},s)\geq\tau$, $\nabla_\theta\Lsdi=0$, leaving $\mathcal{L}_{\mathrm{rec}}$ free to refine intricate makeup details. Makeup removal narrows similarity variance across cosmetic intensities, allowing a single global threshold $\tau$ to remain effective across light, heavy, and artistic styles (\cref{sec:exp_ablation}).

\subsection{Online Pairing and Inference}
\label{sec:training_inference}

\paragraph{Training.}
\looseness=-1 Parameterized as a one-step endpoint model, the makeup remover $D$ is pretrained separately on synthetic same-identity makeup/non-makeup pairs (\cref{sec:suppl_hyperparams_remover}) and kept frozen alongside $\phi$, both to precompute $D(r)$ offline and to evaluate $D(\hat{y})$ differentiably online. Synthetic pairs thus only teach $D$ to recover bare skin, a many-to-one task simpler than cross-identity transfer, while all target makeup details are supervised directly by the real reference $r$. Initialized from the pretrained editor without pseudo-target warm-up, \method optimizes $\theta$ via the penalty relaxation of \eqref{eq:constrained_problem}:
\begin{equation}
\mathcal{L}(\theta)
=\mathbb{E}_{(s,r),\,\epsilon,\,\epsilon'}
\left[\mathcal{L}_{\mathrm{rec}}
+\lambdasdi\,\Lsdi\right],
\label{eq:training_objective}
\end{equation}
where $\lambdasdi$ weights $\Lsdi$. Requiring no synthetic transfer targets, \method samples $(s,r)$ pairs online from source and reference pools with a visibility check that active cosmetic regions in $r$ are visible in $s$ (\cref{sec:suppl_train_details}).

\paragraph{Inference.}
At test time, given an arbitrary $(s,r)$, \method samples $\epsilon\sim\mathcal{N}(0,I)$ and executes only \eqref{eq:single_step_output} in a single forward pass to obtain $\hat{y}$, discarding the training-only reconstruction branch and auxiliary models ($D$ and $\phi$).

\section{Experiments}
\label{sec:exp}

\begin{table*}[t]
\centering
\footnotesize
\setlength{\tabcolsep}{3.4pt}
\caption{Quantitative comparison on 400 test pairs across MT, MT-Wild, LADN, and MF2K (100 per dataset). Superscripts G and Q denote Gemini 4 Hydrogen~\cite{gemini3pro} and Qwen2.5-VL-72B-Instruct~\cite{bai2025qwen25vltechnicalreport}. Time is batch-1 A800 latency at each method's native resolution (Res.) and is not ranked because resolutions differ; neither Res.\ nor Time is reported for API-based commercial models. Best and second-best results are in \textcolor{red}{red} and \textcolor{blue}{blue}.}
\label{tab:main_comparison}
\begin{adjustbox}{max width=\textwidth}
\begin{tabular}{ll cccc cc c c r r}
\toprule
& & \multicolumn{4}{c}{Makeup consistency} & \multicolumn{2}{c}{Identity consistency} & Bkg. & Quality & \multicolumn{2}{c}{Efficiency} \\
\cmidrule(lr){3-6}\cmidrule(lr){7-8}\cmidrule(lr){9-9}\cmidrule(lr){10-10}\cmidrule(lr){11-12}
Type & Method & \MSimG\MetricUp & \MSimQ\MetricUp & CLIP-I\MetricUp & DINO-I\MetricUp & \IDSimG\MetricUp & \IDSimQ\MetricUp & L2-M\MetricDown & FID\MetricDown & Res. & Time (s)\MetricDown \\
\midrule
\multirow{3}{*}{GAN}
  & EleGANt~\cite{yang2022elegant} & 6.12 & 4.44 & 0.9466 & 0.6469 & 9.40 & \textcolor{blue}{9.36} & 37.10 & 71.27 & 256 & 0.56 \\
  & PSGAN~\cite{jiang2020psgan} & 4.72 & 3.41 & 0.9445 & 0.6381 & 9.39 & \textcolor{red}{9.40} & 34.04 & 82.20 & 256 & 0.16 \\
  & CSD-MT~\cite{sun2024content} & 6.24 & 5.50 & 0.9498 & 0.6655 & 9.34 & 9.09 & 3.88 & 65.86 & 256 & 0.09 \\
\midrule
\multirow{7}{*}{Diffusion}
  & SHMT~\cite{sun2024shmt} & 4.99 & 4.11 & 0.9439 & 0.6360 & 9.20 & 9.24 & 6.78 & 70.75 & 256 & 2.84 \\
  & MAD~\cite{ruan2025mad} & 5.20 & 3.93 & 0.9483 & 0.6513 & 8.21 & 8.46 & \textcolor{red}{1.53} & 75.65 & 256 & 95.55 \\
  & StableMakeup~\cite{zhang2025stablemakeup} & 8.08 & 7.99 & \textcolor{red}{0.9663} & \textcolor{red}{0.7455} & 7.27 & 8.70 & 9.45 & \textcolor{blue}{50.20} & 512 & 6.02 \\
  & FLUX-Makeup~\cite{zhu2025flux} & 4.90 & 4.91 & 0.9515 & 0.6576 & \textcolor{red}{9.58} & 9.31 & 5.48 & 54.26 & 1024 & 32.01 \\
  & FRAM~\cite{Gao_2026_CVPR} & 7.58 & 7.29 & 0.9596 & 0.7037 & 8.81 & 9.05 & 5.18 & 50.26 & 512 & 5.41 \\
  & MagicMakeup~\cite{wang2026magicmakeup} & 7.70 & 7.17 & 0.9539 & 0.6754 & 9.17 & 9.24 & 4.23 & 58.08 & 1024 & 80.55 \\
  & ART~\cite{10.1007/978-3-032-37026-6_14} & 8.71 & 8.16 & 0.9573 & 0.6927 & \textcolor{blue}{9.56} & 9.26 & 4.05 & 52.47 & 512 & 11.45 \\
\midrule
\multirow{2}{*}{Commercial}
  & Nano Banana Pro~\cite{nanobananapro} & 8.52 & 7.93 & 0.9609 & 0.7112 & 9.04 & 9.15 & 18.01 & 51.46 & \resultph & \resultph \\
  & GPT-Image-2.6~\cite{gptimage26} & \textcolor{blue}{9.22} & \textcolor{blue}{8.20} & \textcolor{blue}{0.9625} & 0.7090 & 9.49 & 9.30 & 17.62 & 53.75 & \resultph & \resultph \\
\midrule
\multicolumn{2}{l}{\textbf{\method (Ours)}} & \textcolor{red}{9.28} & \textcolor{red}{8.51} & 0.9620 & \textcolor{blue}{0.7175} & 9.32 & 9.14 & \textcolor{blue}{3.72} & \textcolor{red}{47.52} & 512 & 0.63 \\
\bottomrule
\end{tabular}
\end{adjustbox}
\end{table*}

\subsection{Experimental Setup}
\label{sec:exp_settings}

\paragraph{Implementation details.}
\looseness=-1 \method fine-tunes Qwen-Image-2.1 Base~\cite{qwenimage21} with LoRA~\cite{hu2021lora} ($\mathrm{rank}=\alpha=32$) at $512^2$ under a fixed text instruction for 10K updates using AdamW~\cite{loshchilov2017decoupled} ($\text{lr}=10^{-5}$, BF16, batch size 4), with $\lambda_{\mathrm{lp}}=1$, $\lambdasdi=1$, and default threshold $\tau=0.7$. Frozen one-step $D$ (a separate LoRA on the same backbone) and ArcFace R50~\cite{deng2019arcface} $\phi$ follow \cref{sec:training_inference}, with online $(s,r)$ pairs sampled from the MF2K pools curated by ART~\cite{10.1007/978-3-032-37026-6_14} (\cref{sec:suppl_train_details,sec:suppl_hyperparams_remover}).

\paragraph{Benchmarks and baselines.}
Following ART~\cite{10.1007/978-3-032-37026-6_14}, we evaluate on 400 disjoint cross-identity test pairs across MT~\cite{li2018beautygan}, MT-Wild~\cite{jiang2020psgan,liu2021psgan++}, LADN~\cite{gu2019ladn}, and MF2K~\cite{10.1007/978-3-032-37026-6_14} (100 per dataset). We compare \method against 12 baselines across three categories: GAN-based EleGANt~\cite{yang2022elegant}, PSGAN~\cite{jiang2020psgan}, and CSD-MT~\cite{sun2024content}; multi-step diffusion SHMT~\cite{sun2024shmt}, MAD~\cite{ruan2025mad}, StableMakeup~\cite{zhang2025stablemakeup}, FLUX-Makeup~\cite{zhu2025flux}, FRAM~\cite{Gao_2026_CVPR}, MagicMakeup~\cite{wang2026magicmakeup}, and ART~\cite{10.1007/978-3-032-37026-6_14}; and commercial editors Nano Banana Pro~\cite{nanobananapro} and GPT-Image-2.6~\cite{gptimage26} (inference settings in \cref{sec:suppl_baseline_configs}).

\paragraph{Evaluation metrics.}
\looseness=-1 All inputs and outputs are resized to $512^2$, where Gemini 4 Hydrogen~\cite{gemini3pro} and Qwen2.5-VL-72B-Instruct~\cite{bai2025qwen25vltechnicalreport} independently score makeup consistency ($\MSimG$, $\MSimQ$, 0--10) under the ART prompt~\cite{10.1007/978-3-032-37026-6_14} and makeup-tolerant identity consistency ($\IDSimG$, $\IDSimQ$, 0--10) under a dedicated rubric (\cref{sec:suppl_vlm_rubrics}), alongside CLIP-I~\cite{pmlr-v139-radford21a} and DINO-I~\cite{simeoni2025dinov3}. We further report non-facial RGB RMSE (L2-M)~\cite{zhang2025stablemakeup}, pooled FID~\cite{heusel2017gans} across the four benchmarks, and batch-1 RGB-to-RGB latency on one NVIDIA A800 GPU at each method's native resolution (\cref{sec:suppl_latency_vram,sec:suppl_eval_protocol}).

\subsection{Comparison with State-of-the-Art Methods}
\label{sec:exp_comparison}

\begin{figure*}[!t]
\centering
\includegraphics[width=\textwidth]{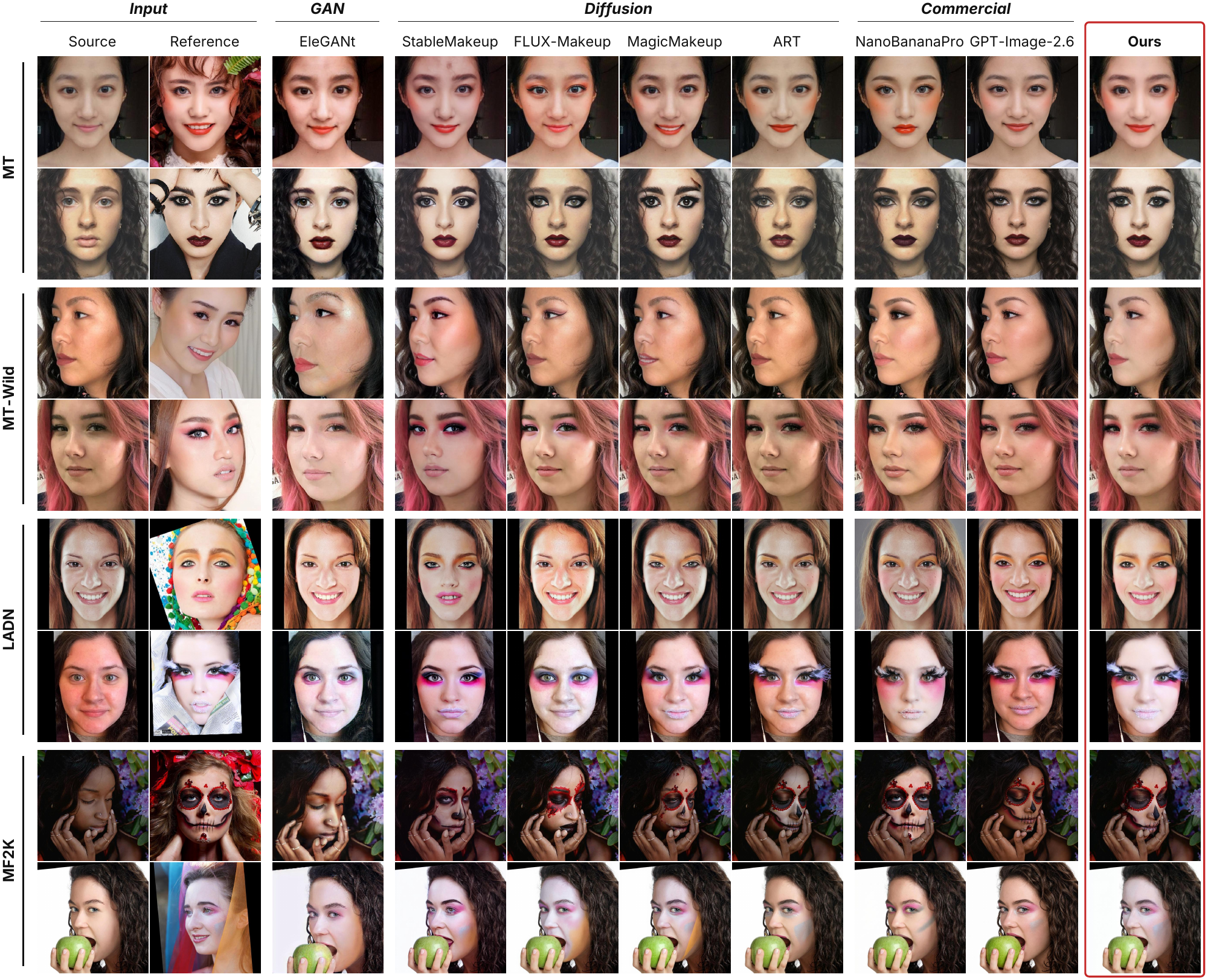}
\caption{Qualitative comparison on MT, MT-Wild, LADN, and MF2K spanning daily cosmetics, bold eye and brow makeup, profile poses, artistic face paint, and hand or object occlusions. \method reproduces multi-layered colors and localized patterns while preserving source identity and background (additional visual comparisons in \cref{sec:suppl_gallery}).}
\label{fig:qualitative_comparison}
\end{figure*}

\paragraph{Quantitative comparison.}
In \cref{tab:main_comparison}, \method ranks first on both makeup evaluators with $\MSimG=9.28$ and $\MSimQ=8.51$, surpassing commercial GPT-Image-2.6 and the strongest open-source baseline ART, and achieves the best pooled FID and second-highest DINO-I. StableMakeup tops CLIP-I and DINO-I, while its $\IDSimG$ is the lowest of all 13 methods. Per-dataset results in \cref{tab:suppl_per_dataset} show that \method leads all open-source baselines on all four benchmarks under both VLMs, with the largest gain over ART on unconstrained poses in MT-Wild ($9.19/8.20$ vs.\ $8.21/7.52$).

On identity preservation, \method maintains high $\IDSimG/\IDSimQ$ scores of $9.32/9.14$, outperforming Nano Banana Pro, MagicMakeup, and FRAM in $\IDSimG$. \method ranks second on L2-M at $3.72$, behind only MAD; commercial editors show larger non-facial changes. \method takes \textbf{0.63\,s} at $512^2$, running \textbf{8.6$\times$}, \textbf{9.6$\times$}, and \textbf{18.1$\times$} faster than same-resolution FRAM, StableMakeup, and ART.

\paragraph{Qualitative comparison.}
\looseness=-1 In \cref{fig:qualitative_comparison}, EleGANt and FLUX-Makeup barely transfer the dual-tone eyeshadow (row~5), and EleGANt omits the skull paint (row~7) and the blue cheek paint (row~8). Only ART, the two commercial editors, and \method reproduce the white feather lashes (row~6). Several baselines also copy non-makeup content from the reference: StableMakeup, FLUX-Makeup, and MagicMakeup add orange cheek patches in the color of its occluding veil (row~8), and StableMakeup replaces the toothy smile with the reference's parted lips (row~5). In the skull-paint example (row~7), StableMakeup and Nano Banana Pro open the closed eyes and MagicMakeup partially opens them, whereas ART, GPT-Image-2.6, and \method keep them closed and render the rhinestone-rimmed eye sockets over the eyelids.

\paragraph{User study.}
\Cref{tab:user_study} reports 1,536 blind ratings from 16 participants, who scored randomized outputs of eight diffusion and commercial methods on a 1--5 scale (\cref{sec:suppl_user_study}). \method ranks \textbf{first in makeup similarity}, scoring 3.906 against 3.609 for GPT-Image-2.6. On identity consistency, \method outperforms both commercial editors, FRAM, and StableMakeup, while ART, MagicMakeup, and FLUX-Makeup rate higher. On image quality, \method ranks \textbf{first among all dedicated makeup transfer models} in 1 NFE, trailing only the two commercial editors.

\subsection{Ablation Studies}
\label{sec:exp_ablation}

\paragraph{Backbone-controlled comparison and multi-resolution efficiency.}
\Cref{tab:backbone_efficiency} compares ART on FLUX.1 Kontext~\cite{labs2025flux} at 28 NFE, zero-shot Qwen-Image-2.1 (Qwen base) and same-backbone ART-Qwen at 40 NFE, and \method at 1 NFE. Qwen base scores $\MSimG/\MSimQ=5.98/5.38$, and ART-Qwen, which applies reference reconstruction to a noised proxy, scores $7.10/6.70$. On the same backbone, \method reaches $9.28/8.51$ in 1 NFE while preserving source identity. Across $512^2$, $1024^2$, and $2048^2$, \method takes \textbf{0.63\,s}, \textbf{2.37\,s}, and \textbf{12.63\,s}, running \textbf{9.4--12.6$\times$} faster than ART-Qwen and \textbf{18.1--29.1$\times$} faster than ART.

\paragraph{One-step final-output supervision and online pairing.}
In \cref{tab:carrier_ablation}, switching supervision on the same 2,000 fixed pairs from a noised proxy at $\sigma=0.6$ to the pure-noise output at $\sigma=1$ aligns training with inference, raising $\MSimG/\MSimQ$ from $7.96/7.25$ to $8.92/8.24$ and lowering L2-M from $4.65$ to $4.24$. Because pure-noise generation requires no synthetic transfer targets, unlocking online cross-pool pairing further improves $\MSimG/\MSimQ$ to $9.28/8.51$ and reduces L2-M to $3.72$.

\paragraph{Selective De-Makeup Identity (\sdi) constraint.}
\Cref{tab:identity_ablation} corroborates both degenerate solutions in \cref{sec:formulation} and our dual decoupling in \cref{sec:selective_sdi}. Without identity supervision, the Rec-only variant copies the reference portrait ($\hat{y}\approx r$), inflating $\MSimG$ to $10.00$ while collapsing $\IDSimG$ to $0.01$ and losing the source background. Conversely, Direct-cont and DM-cont, which apply continuous identity losses to all samples, return bare-faced sources ($\hat{y}\approx s$) and collapse $\MSimG$ to $0.61\text{--}0.62$. Sample-wise hinge activation at $\tau=0.7$ prevents both collapses. Direct-hinge, which compares made-up outputs, still penalizes heavy cosmetics as identity drift, limiting $\MSimG/\MSimQ$ to $7.96/7.50$; DM-hinge, the full \method, evaluates identity after makeup removal, avoiding these false penalties and reaching $9.28/8.51$. Offline verification across light, heavy, and artistic transfers in \cref{fig:framework}(a) confirms this (\cref{sec:suppl_demakeup_necessity}): raw ArcFace R50 falsely rejects \textbf{30.42\%} of identity-preserving outputs below $\tau=0.7$, reaching \textbf{60.68\%} on artistic makeup, whereas output-only removal cuts false rejects to \textbf{1.94\%} while keeping false accepts at zero. Independent InsightFace \texttt{buffalo\_l}~\cite{guo2021sample,zhu2021webface260m} reproduces this recovery, and since $s$ is already bare-faced, output-only removal achieves most of the gain of bilateral removal.

\begin{table}[t]
\centering
\small
\setlength{\tabcolsep}{4.5pt}
\caption{Blind user study across MT, MT-Wild, LADN, and MF2K (1--5 rating scale). Best and second-best results are in \textcolor{red}{red} and \textcolor{blue}{blue}.}
\label{tab:user_study}
\begin{adjustbox}{max width=\columnwidth}
\begin{tabular}{lccc}
\toprule
Method & Makeup\MetricUp & Identity\MetricUp & Image quality\MetricUp \\
\midrule
StableMakeup~\cite{zhang2025stablemakeup} & 2.453 & 2.109 & 2.266 \\
FLUX-Makeup~\cite{zhu2025flux} & 2.000 & 3.594 & 2.969 \\
FRAM~\cite{Gao_2026_CVPR} & 2.234 & 3.156 & 2.563 \\
MagicMakeup~\cite{wang2026magicmakeup} & 2.859 & \textcolor{blue}{3.672} & 3.063 \\
ART~\cite{10.1007/978-3-032-37026-6_14} & 3.109 & \textcolor{red}{3.844} & 3.516 \\
Nano Banana Pro~\cite{nanobananapro} & 3.031 & 3.016 & \textcolor{blue}{3.609} \\
GPT-Image-2.6~\cite{gptimage26} & \textcolor{blue}{3.609} & 3.516 & \textcolor{red}{4.094} \\
\midrule
\textbf{\method (Ours)} & \textcolor{red}{3.906} & 3.547 & 3.531 \\
\bottomrule
\end{tabular}
\end{adjustbox}
\end{table}

\begin{table}[t]
\centering
\small
\setlength{\tabcolsep}{2.8pt}
\caption{Backbone-controlled comparison and multi-resolution A800 latency across $512^2$, $1024^2$, and $2048^2$ on FLUX.1 Kontext~\cite{labs2025flux} (FLUX.1-K) and Qwen-Image-2.1~\cite{qwenimage21} (Qwen-2.1).}
\label{tab:backbone_efficiency}
\begin{adjustbox}{max width=\columnwidth}
\begin{tabular}{ll c cccc rrr}
\toprule
& & & & & & & \multicolumn{3}{c}{Time (s)\MetricDown} \\
\cmidrule(lr){8-10}
Method & Backbone & NFE\MetricDown & \MSimG\MetricUp & \MSimQ\MetricUp & \IDSimG\MetricUp & \IDSimQ\MetricUp & 512 & 1024 & 2048 \\
\midrule
ART~\cite{10.1007/978-3-032-37026-6_14} & FLUX.1-K & 28 & 8.71 & 8.16 & 9.56 & 9.26 & 11.45 & 49.93 & 367.25 \\
Qwen base & Qwen-2.1 & 40 & 5.98 & 5.38 & 9.66 & 9.41 & 4.69 & 20.37 & 143.98 \\
ART-Qwen & Qwen-2.1 & 40 & 7.10 & 6.70 & 9.47 & 9.28 & 5.92 & 24.70 & 159.24 \\
\midrule
\textbf{\method} & \textbf{Qwen-2.1} & \textbf{1} & \textbf{9.28} & \textbf{8.51} & \textbf{9.32} & \textbf{9.14} & \textbf{0.63} & \textbf{2.37} & \textbf{12.63} \\
\bottomrule
\end{tabular}
\end{adjustbox}
\end{table}

\begin{table}[t]
\centering
\small
\setlength{\tabcolsep}{3.2pt}
\caption{Ablation on final-output supervision ($\sigma=1$ vs.\ noised proxy $\sigma=0.6$) and online pairing under one-step pure-noise inference ($\tau=0.7$).}
\label{tab:carrier_ablation}
\begin{adjustbox}{max width=\columnwidth}
\begin{tabular}{ll ccccc}
\toprule
Training start & Pairing & \MSimG\MetricUp & \MSimQ\MetricUp & \IDSimG\MetricUp & \IDSimQ\MetricUp & L2-M\MetricDown \\
\midrule
Noised proxy ($\sigma=0.6$) & Fixed & 7.96 & 7.25 & 9.64 & 9.36 & 4.65 \\
Pure noise ($\sigma=1$) & Fixed & 8.92 & 8.24 & 9.55 & 9.22 & 4.24 \\
\textbf{Pure noise ($\sigma=1$)} & \textbf{Online} & \textbf{9.28} & \textbf{8.51} & \textbf{9.32} & \textbf{9.14} & \textbf{3.72} \\
\bottomrule
\end{tabular}
\end{adjustbox}
\end{table}

\begin{table}[t]
\centering
\small
\setlength{\tabcolsep}{3.4pt}
\caption{Ablation of the \sdi constraint under online pairing. Rec-only omits identity supervision. Direct and DM compute identity similarity to $s$ on $\hat{y}$ and on its de-makeup version $D(\hat{y})$, respectively; cont applies a continuous identity loss to all samples, whereas hinge activates only below $\tau=0.7$.}
\label{tab:identity_ablation}
\begin{adjustbox}{max width=\columnwidth}
\begin{tabular}{l cc ccccc}
\toprule
Variant & DM & Hinge & \MSimG\MetricUp & \MSimQ\MetricUp & \IDSimG\MetricUp & \IDSimQ\MetricUp & L2-M\MetricDown \\
\midrule
Rec-only & -- & -- & 10.00 & 9.56 & 0.01 & 3.88 & 114.14 \\
\midrule
Direct-cont & $\times$ & $\times$ & 0.61 & 1.07 & 9.99 & 9.96 & 3.72 \\
Direct-hinge & $\times$ & $\checkmark$ & 7.96 & 7.50 & 9.73 & 9.36 & 4.15 \\
DM-cont & $\checkmark$ & $\times$ & 0.62 & 1.09 & 10.00 & 9.95 & 3.95 \\
\midrule
\textbf{DM-hinge (\method)} & $\checkmark$ & $\checkmark$ & \textbf{9.28} & \textbf{8.51} & \textbf{9.32} & \textbf{9.14} & \textbf{3.72} \\
\bottomrule
\end{tabular}
\end{adjustbox}
\end{table}

\paragraph{Identity threshold $\tau$ and selective activation.}
As \cref{fig:framework}(b) shows, varying the tolerance threshold $\tau$ controls the trade-off between identity anchoring and cosmetic freedom (\cref{sec:suppl_tau_ablation}). An overly loose $\tau=0.4$ permits facial geometry and expression, such as eye openness, to drift toward $r$, whereas an overly strict $\tau=0.9$ approaches the ceiling of same-person bare-faced similarity, pulling outputs back toward $s$ and attenuating lip and eye makeup; our default $\tau=0.7$ balances both. Makeup fidelity remains stably high across $\tau\in[0.5,0.8]$. Near convergence, only \textbf{7.6\%} of training pairs trigger nonzero $\Lsdi$ gradients at $\tau=0.7$ and \textbf{4.0--11.3\%} across $\tau\in[0.4,0.9]$, verifying sparse, on-demand boundary intervention.

\subsection{Limitations}
\label{sec:exp_limitations}
\method transfers cosmetics observed in $r$ onto facial regions visible in $s$, and two cases make this transfer difficult. First, 3D facial decorations and extreme colored lighting entangle cosmetics with facial geometry or illumination, which can leave local artifacts in the transferred portrait. Second, under severe cross-pose self-occlusion, patterns hidden in $r$ must be completed without direct observation and may be mapped inaccurately (boundary cases in \cref{sec:suppl_failures}).

\section{Conclusion}
\label{sec:conclusion}

We presented Reconstruct and Verify (\method), a one-step diffusion framework that directly supervises its generated portrait with two unpaired real inputs. The supervision treats makeup and identity asymmetrically: reference reconstruction continuously refines cosmetic details, while \sdi verifies source identity after makeup removal and intervenes only below a threshold. One-step generation from pure noise requires no synthetic transfer targets, enabling online pairing of source and reference portraits. On four benchmarks and in a user study, \method delivers state-of-the-art makeup fidelity and high visual quality while retaining source identity and background, taking 0.63\,s at $512^2$ and running 8.6--18.1$\times$ faster than diffusion-based makeup transfer methods at the same resolution.

Beyond makeup, continuous attribute reconstruction and on-demand content verification may extend to unpaired exemplar-guided editing. Future work will explore geometry and lighting disentanglement as well as visibility-guided correspondence under self-occlusion.

{
    \small
    \bibliographystyle{ieeenat_fullname}
    \bibliography{main}
}

\ifdefined\withsuppl
\ifdefined\withsuppl
\clearpage
\iftoggle{cvprfinal}{}{\resetlinenumber}
\fi
\maketitlesupplementary

\setcounter{section}{0}
\setcounter{table}{0}
\setcounter{figure}{0}
\setcounter{equation}{0}
\renewcommand{\thesection}{\Alph{section}}
\renewcommand{\theHsection}{suppl.\Alph{section}}
\renewcommand{\thetable}{\Alph{table}}
\renewcommand{\theHtable}{suppl.\Alph{table}}
\renewcommand{\thefigure}{\Alph{figure}}
\renewcommand{\theHfigure}{suppl.\Alph{figure}}
\renewcommand{\theequation}{\Alph{equation}}
\renewcommand{\theHequation}{suppl.\Alph{equation}}

\setcounter{topnumber}{4}
\setcounter{bottomnumber}{2}
\setcounter{totalnumber}{6}
\setcounter{dbltopnumber}{3}
\renewcommand{\topfraction}{0.92}
\renewcommand{\bottomfraction}{0.85}
\renewcommand{\textfraction}{0.06}
\renewcommand{\floatpagefraction}{0.80}
\renewcommand{\dbltopfraction}{0.92}
\renewcommand{\dblfloatpagefraction}{0.70}
\makeatletter\@clubpenalty=10000\makeatother
\clubpenalty=10000
\widowpenalty=10000
\displaywidowpenalty=10000

\section*{Overview}
This supplementary material provides additional visual results, method validations, extended benchmark analyses, and implementation details:
\begin{itemize}[leftmargin=0.85em, labelsep=0.35em, itemsep=2pt, topsep=3pt, label=\textendash]
    \item \textbf{Section~\ref{sec:suppl_highres_eff}: High-Resolution Synthesis and Efficiency.} This section presents one-step $2048\times 2048$ synthesis and multi-scale evaluations, diverse cross-style transfer results, and end-to-end inference latency and memory breakdowns.\looseness=-1
    \item \textbf{Section~\ref{sec:suppl_mechanism_ablation}: Method Validation and Ablation Studies.} This section validates real-reference reconstruction and cross-image attention in one-step transfer, examines makeup removal for identity verification, and presents ablations on the identity threshold $\tau$, continuous identity weight $\lambdasdi$, and makeup remover $D$.
    \item \textbf{Section~\ref{sec:suppl_quant_eval}: Extended Evaluations and Identity Analysis.} This section provides per-dataset quantitative results, statistical significance tests and third-party VLM evaluations, identity analysis across makeup intensities, extended qualitative comparisons, and boundary cases.
    \item \textbf{Section~\ref{sec:suppl_impl}: Implementation and Evaluation Protocols.} This section details the training data pools and offline visibility filtering, training hyperparameters and task prompts, baseline and API configurations, objective metrics, VLM rubrics, and user study protocols.
\end{itemize}

\section{High-Resolution Synthesis and Efficiency}
\label{sec:suppl_highres_eff}

\subsection{One-Step 2K High-Resolution Synthesis}
\label{sec:suppl_multires}

Main-paper \cref{tab:backbone_efficiency} reports quality metrics under the unified $512^2$ benchmark protocol alongside inference latency across $512^2$, $1024^2$, and $2048^2$. Here we provide the complete multi-resolution quantitative results (\cref{tab:suppl_multires_quant}) and visual comparisons (\cref{fig:suppl_multires}). Averaged across the four benchmarks, \method maintains consistent makeup fidelity, identity consistency, and image quality from $512^2$ to $2048^2$. Visually, global cosmetic placement and facial geometry remain aligned across scales, while higher resolutions render sharper fine details such as lash tips, shimmer granules, and vertical lip creases in \cref{fig:suppl_multires}, taking 0.63\,s at $512^2$, 2.37\,s at $1024^2$, and 12.63\,s at $2048^2$ (\cref{tab:suppl_efficiency}).\looseness=-1

\begin{table}[!htb]
\centering
\footnotesize
\setlength{\tabcolsep}{1.9pt}
\caption{\textbf{Multi-resolution quantitative evaluation across $512^2$, $1024^2$, and $2048^2$ averaged over the four benchmarks.} Top row: fixed-$512^2$ benchmark setting (\cref{tab:main_comparison}); bottom rows: 1-NFE multi-scale setting (\cref{sec:suppl_hyperparams_remover}).}
\label{tab:suppl_multires_quant}
\begin{adjustbox}{max width=\columnwidth}
\begin{tabular}{lc cccc cc c c r}
\toprule
Setting & Res. & \MSimG\MetricUp & \MSimQ\MetricUp & CLIP-I\MetricUp & DINO-I\MetricUp & \IDSimG\MetricUp & \IDSimQ\MetricUp & L2-M\MetricDown & FID\MetricDown & Time\MetricDown \\
\midrule
Fixed $512^2$ & $512^2$ & 9.28 & 8.51 & 0.9620 & 0.7175 & 9.32 & 9.14 & 3.72 & 47.52 & 0.63 \\
\midrule
\multirow{3}{*}{Multi-scale} & $512^2$  & 9.29 & 8.53 & 0.9629 & 0.7213 & 9.16 & 9.05 & 4.05 & 47.63 & 0.63 \\
 & $1024^2$ & 9.23 & 8.50 & 0.9629 & 0.7228 & 9.12 & 9.05 & 2.80 & 46.84 & 2.37 \\
 & $2048^2$ & 9.23 & 8.50 & 0.9627 & 0.7215 & 9.01 & 9.05 & 2.90 & 47.31 & 12.63 \\
\bottomrule
\end{tabular}
\end{adjustbox}
\end{table}

\begin{figure*}[p]
\centering
\includegraphics[width=\textwidth,height=0.86\textheight,keepaspectratio]{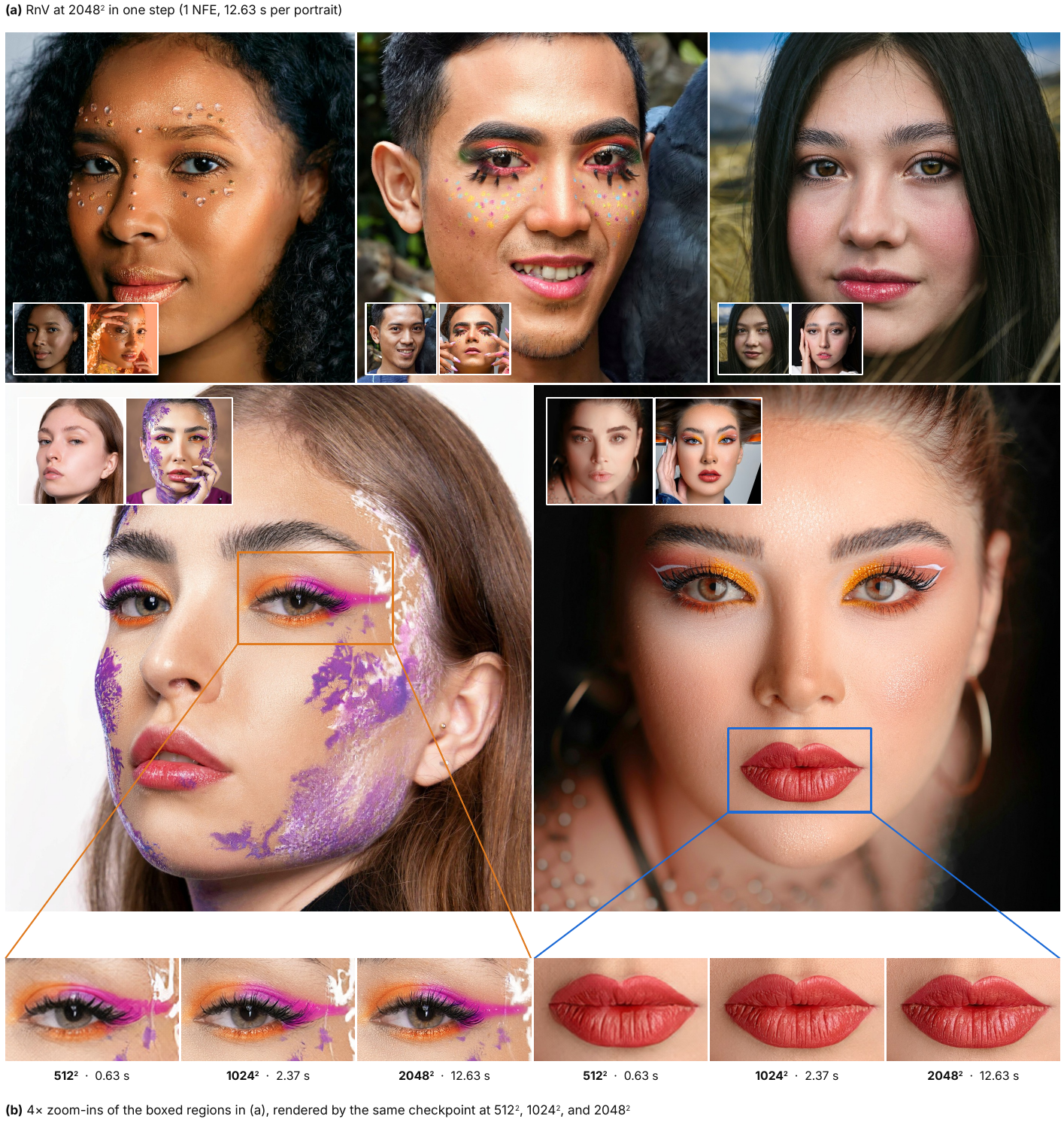}
\caption{\textbf{One-step $2048^2$ synthesis and multi-resolution zoom-in comparison.} \textbf{(a)}~Direct 1-NFE $2048^2$ outputs (12.63\,s per portrait; inlaid thumbnails show $(s,r)$). \textbf{(b)}~Corresponding zoom-ins rendered by the same multi-scale checkpoint at $512^2$, $1024^2$, and $2048^2$.}
\label{fig:suppl_multires}
\end{figure*}

\subsection{Diverse Cross-Style Makeup Transfer}
\label{sec:suppl_multistyle}

\Cref{fig:suppl_multistyle_grid} pairs diverse bare-faced portraits with reference styles spanning everyday cosmetics, glitter embellishments, and theatrical face paint. Across varying poses, expressions, complexions, and hair or hand occlusions, \method adapts each style naturally to the source anatomy while preserving identity and background.\looseness=-1

\begin{figure*}[p]
\centering
\includegraphics[width=\textwidth,height=0.86\textheight,keepaspectratio]{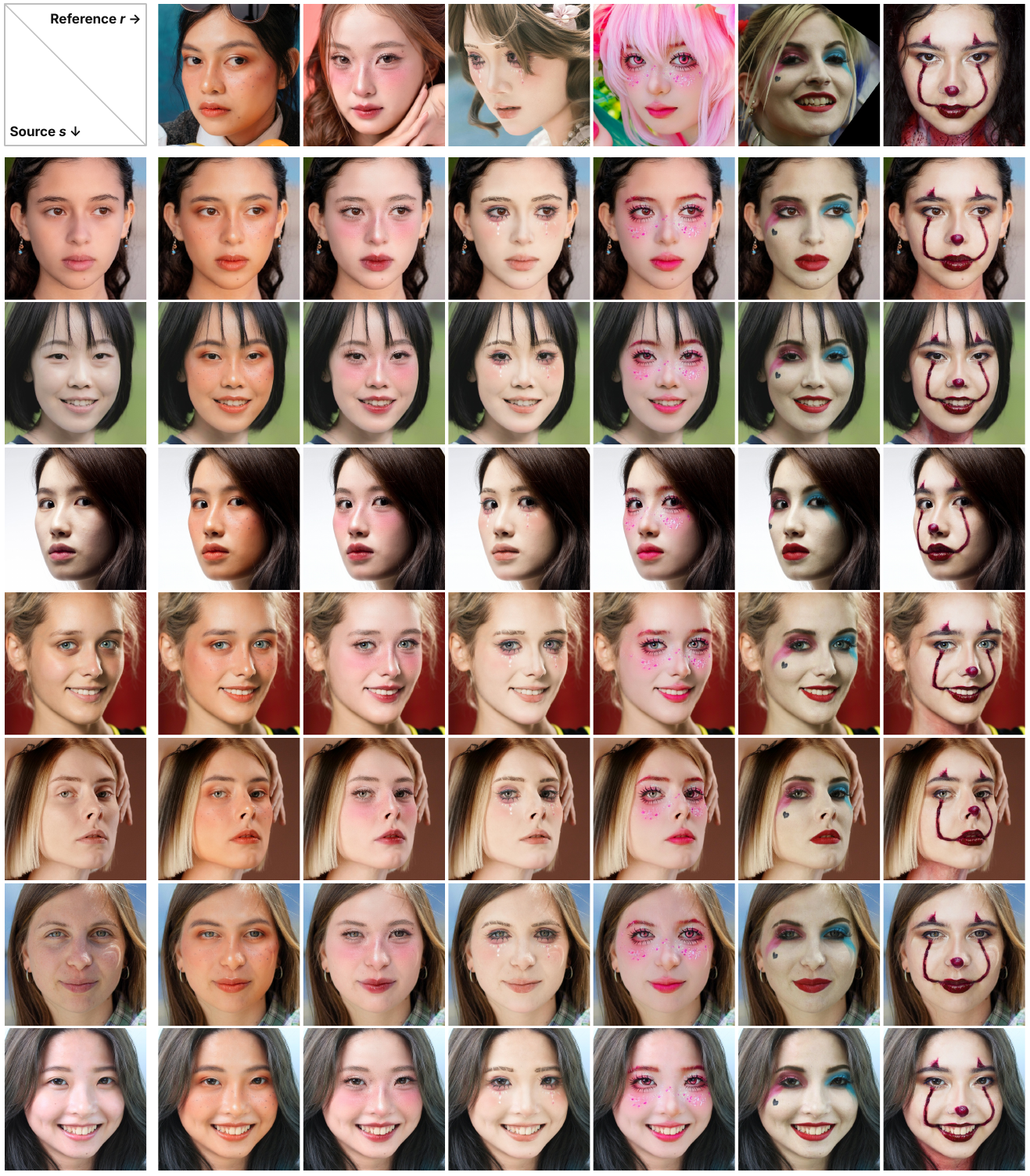}
\caption{\textbf{Additional cross-style makeup transfer results} pairing bare-faced source portraits (left column) with reference cosmetic styles (top row) in 1 NFE.}
\label{fig:suppl_multistyle_grid}
\end{figure*}

\subsection{Inference Latency and Memory Footprint}
\label{sec:suppl_latency_vram}

\Cref{tab:suppl_efficiency} reports batch-1 latency and peak allocated GPU memory on a single NVIDIA A800-80GB GPU. In \method, the single DiT forward pass $v_\theta$ accounts for $59.6\%\text{--}71.5\%$ of total runtime while condition encoding and VAE encode/decode execute once. Eliminating iterative DiT denoising yields $7.4\text{--}18.1\times$ speedups over multi-step diffusion baselines at $512^2$ and $8.6\text{--}34.0\times$ speedups across $1024^2$--$2048^2$, executing a single cache-free pass within 32.24--56.98\,GiB of GPU memory.

\begin{table*}[!t]
\centering
\footnotesize
\setlength{\tabcolsep}{4.0pt}
\caption{\textbf{End-to-end inference latency and peak GPU memory across resolutions.} Batch-1 online RGB-to-RGB wall-clock latency (s) and PyTorch peak allocated GPU memory (GiB) are averaged over 10 measured pairs after 2 warmups on a single NVIDIA A800-80GB GPU (including required online preprocessing while excluding one-time model loading and disk I/O).}
\label{tab:suppl_efficiency}
\begin{adjustbox}{max width=\textwidth}
\begin{tabular}{ll c cccc cccc}
\toprule
 & & & \multicolumn{4}{c}{End-to-End Time (s)\MetricDown} & \multicolumn{4}{c}{Peak VRAM (GiB)\MetricDown} \\
\cmidrule(lr){4-7}\cmidrule(lr){8-11}
Method & Backbone & Steps & $256^2$ & $512^2$ & $1024^2$ & $2048^2$ & $256^2$ & $512^2$ & $1024^2$ & $2048^2$ \\
\midrule
EleGANt~\cite{yang2022elegant} & Task-Specific CNN-GAN & 1 & 0.56 & \resultph & \resultph & \resultph & 0.39 & \resultph & \resultph & \resultph \\
PSGAN~\cite{jiang2020psgan} & Task-Specific CNN-GAN & 1 & 0.16 & \resultph & \resultph & \resultph & 0.67 & \resultph & \resultph & \resultph \\
CSD-MT~\cite{sun2024content} & Task-Specific CNN-GAN & 1 & 0.09 & \resultph & \resultph & \resultph & 0.34 & \resultph & \resultph & \resultph \\
SHMT~\cite{sun2024shmt} & Task-Specific Latent Diffusion U-Net & 50 & 2.84 & \resultph & \resultph & \resultph & 4.36 & \resultph & \resultph & \resultph \\
MAD~\cite{ruan2025mad} & Task-Specific Diffusion U-Net & 179+180 & 95.55 & \resultph & \resultph & \resultph & 2.21 & \resultph & \resultph & \resultph \\
\midrule
StableMakeup~\cite{zhang2025stablemakeup} & Stable Diffusion v1.5 & 30 & \resultph & 6.02 & \resultph & \resultph & \resultph & 9.28 & \resultph & \resultph \\
FRAM~\cite{Gao_2026_CVPR} & Stable Diffusion v2.1-base & 50 & \resultph & 5.41 & \resultph & \resultph & \resultph & 9.58 & \resultph & \resultph \\
FLUX-Makeup~\cite{zhu2025flux} & FLUX.1-Kontext-dev & 25 & \resultph & \resultph & 32.01 & \resultph & \resultph & \resultph & 35.31 & \resultph \\
MagicMakeup~\cite{wang2026magicmakeup} & FLUX.1-Kontext-dev & 28 & \resultph & \resultph & 80.55 & \resultph & \resultph & \resultph & 39.99 & \resultph \\
ART~\cite{10.1007/978-3-032-37026-6_14} & FLUX.1-Kontext-dev & 28 & \resultph & 11.45 & 49.93 & 367.25 & \resultph & 32.46 & 35.00 & 45.14 \\
Qwen base~\cite{qwenimage21} & Qwen-Image-2.1 Base & 40 & \resultph & 4.69 & 20.37 & 143.98 & \resultph & 33.07 & 41.00 & 72.71 \\
\midrule
\textbf{\method (Ours)} & \textbf{Qwen-Image-2.1 Base} & \textbf{1} & \resultph & \textbf{0.63} & \textbf{2.37} & \textbf{12.63} & \resultph & \textbf{32.24} & \textbf{37.19} & \textbf{56.98} \\
\quad \textit{-- Condition \& vision--language encoding} & & & & 0.141 {\scriptsize(22.4\%)} & 0.391 {\scriptsize(16.6\%)} & 1.863 {\scriptsize(14.8\%)} & & & & \\
\quad \textit{-- VAE encoding $\mathrm{Enc}$ ($s$ \& $r$)} & & & & 0.035 {\scriptsize(\phantom{0}5.5\%)} & 0.131 {\scriptsize(\phantom{0}5.6\%)} & 0.522 {\scriptsize(\phantom{0}4.1\%)} & & & & \\
\quad \textit{-- DiT 1-NFE forward $v_\theta$} & & & & 0.375 {\scriptsize(59.6\%)} & 1.538 {\scriptsize(65.3\%)} & 9.019 {\scriptsize(71.5\%)} & & & & \\
\quad \textit{-- VAE decoding $\mathrm{Dec}$} & & & & 0.057 {\scriptsize(\phantom{0}9.0\%)} & 0.211 {\scriptsize(\phantom{0}8.9\%)} & 0.849 {\scriptsize(\phantom{0}6.7\%)} & & & & \\
\quad \textit{-- Image resizing \& tensor conversion} & & & & 0.022 {\scriptsize(\phantom{0}3.5\%)} & 0.084 {\scriptsize(\phantom{0}3.6\%)} & 0.361 {\scriptsize(\phantom{0}2.9\%)} & & & & \\
\bottomrule
\end{tabular}
\end{adjustbox}
\end{table*}

\section{Method Validation and Ablation Studies}
\label{sec:suppl_mechanism_ablation}

\subsection{Validation of Real-Reference Reconstruction}
\label{sec:suppl_recon_verify}

To verify whether minimizing the reference reconstruction loss $\mathcal{L}_{\mathrm{rec}}$ in Eq.~\eqref{eq:rec_loss} supervises visible cosmetics in the transferred portrait $\hat{y}=T_\theta(s,r)$ rather than residual cues in the de-makeup reference portrait $D(r)$ or imperceptible coding, we fix $D(r)$ and the reconstruction noise $\epsilon'$ per sample across the four benchmarks and vary the second input passed to the shared generator $T_\theta(D(r), \cdot)$ in \cref{tab:suppl_recon_check,fig:suppl_six_tuple}:
(i)~replacing $\hat{y}$ with the bare-faced source $s$ nearly doubles reconstruction error and produces bare-faced outputs in col.~6, showing that $D(r)$ retains no residual-makeup shortcut sufficient to recover $r$;
(ii)~supplying a mismatched transfer $\hat{y}'=T_\theta(s,r_{\mathrm{other}})$ raises error further because $T_\theta(D(r),\hat{y}')$ renders $r_{\mathrm{other}}$'s makeup onto $D(r)$ in col.~7; and
(iii)~compared with the default training path (\cref{sec:suppl_hyperparams_remover}), quantizing $\hat{y}$ to 8-bit $\mathrm{PNG}(\hat{y})$ or lossy $\mathrm{JPEG}_{75}(\hat{y})$ and re-encoding through the VAE encoder $\mathrm{Enc}$ in col.~8 closely matches reconstruction accuracy, confirming that second-pass reconstruction relies on visible RGB cosmetics rather than latent or fragile high-frequency shortcuts.

\begin{table}[!htb]
\centering
\footnotesize
\setlength{\tabcolsep}{4.0pt}
\caption{\textbf{Validation of real-reference reconstruction across the four benchmarks.} Holding precomputed $D(r)$ and reconstruction noise $\epsilon'$ fixed per sample, we vary the second input passed into $T_\theta(D(r), \cdot)$ and measure full-latent MSE against $z_r=\mathrm{Enc}(r)$ and facial VGG-LPIPS~\cite{zhang2018unreasonable} (over parsed face regions) against $r$.}
\label{tab:suppl_recon_check}
\begin{adjustbox}{max width=\columnwidth}
\begin{tabular}{ll cc}
\toprule
Condition input & Diagnostic purpose & Latent MSE\MetricDown & Facial LPIPS\MetricDown \\
\midrule
\textbf{$\hat{y}=T_\theta(s,r)$} & \textbf{Default training path} & \textbf{0.0318} & \textbf{0.0973} \\
$\mathrm{PNG}(\hat{y})$ & 8-bit $\mathrm{Dec}\!\to\!\mathrm{Enc}$ round-trip & 0.0347 & 0.0979 \\
$\mathrm{JPEG}_{75}(\hat{y})$ & Check invisible high-freq.\ coding & 0.0364 & 0.1038 \\
$s$ & Check $D(r)$ residual shortcut & 0.0572 & 0.1826 \\
$\hat{y}'=T_\theta(s,r_{\mathrm{other}})$ & Check semantic condition reliance & 0.0699 & 0.2250 \\
\bottomrule
\end{tabular}
\end{adjustbox}
\end{table}

\begin{figure*}[p]
\centering
\includegraphics[width=0.98\textwidth]{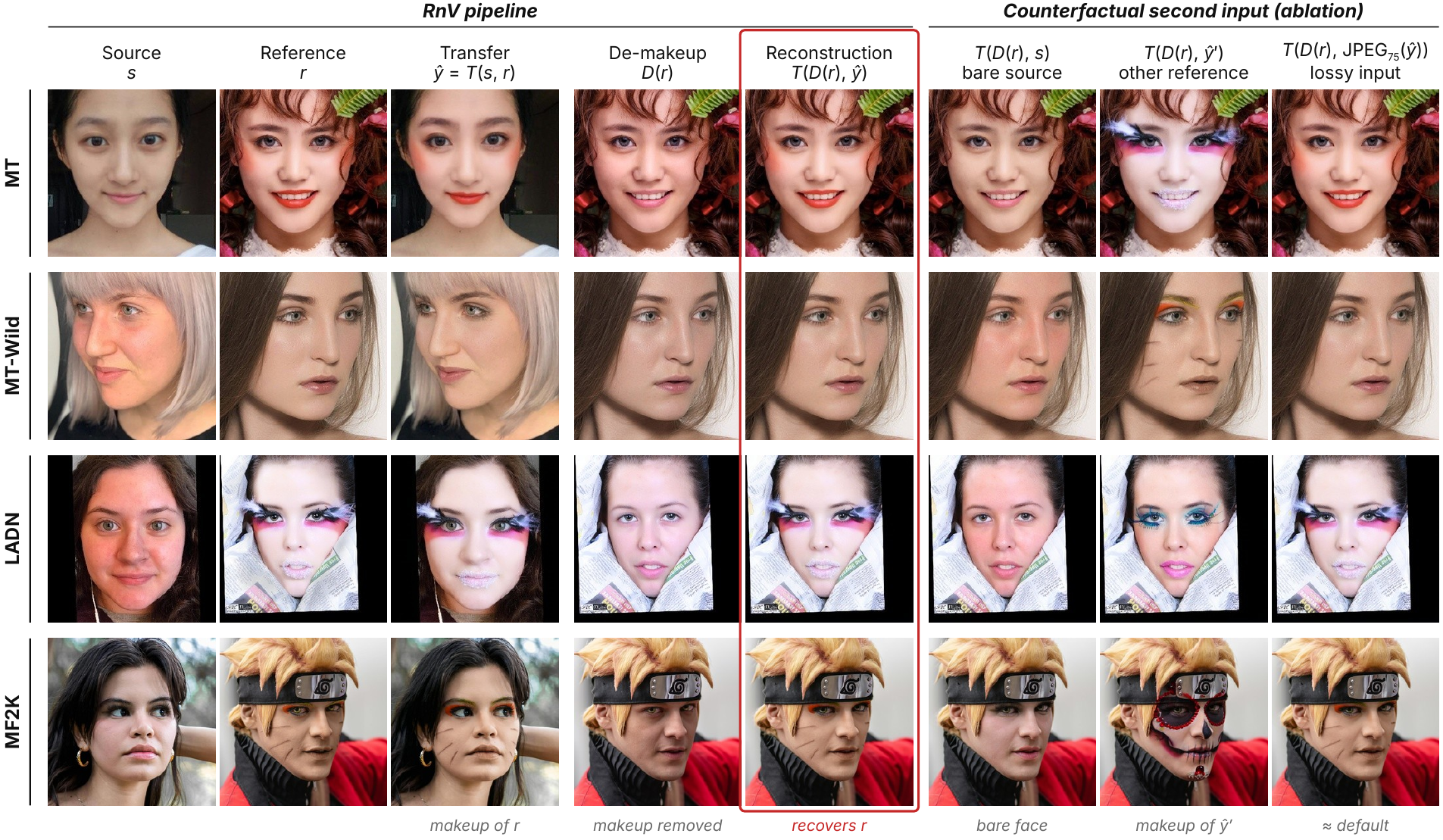}
\caption{\textbf{Second-pass reference reconstruction $T_\theta(D(r), \cdot)$ across counterfactual second inputs with fixed $D(r)$ and $\epsilon'$.} Columns show $(s, r, \hat{y}, D(r))$ followed by reconstructions conditioned on default $\hat{y}$ (col.~5), bare-faced $s$ (col.~6), mismatched $\hat{y}'=T_\theta(s,r_{\mathrm{other}})$ (col.~7), and lossy $\mathrm{JPEG}_{75}(\hat{y})$ (col.~8).}
\label{fig:suppl_six_tuple}
\end{figure*}

\subsection{Cross-Image Attention in One-Step Transfer}
\label{sec:suppl_attention_sec}

\Cref{fig:suppl_attention} compares cross-image attention from generated cosmetic regions in the transferred portrait $\hat{y}$ onto reference tokens $r$ in 1 NFE ($\sigma=1$) before (Qwen base) and after (\method) training, averaged across layers 8, 16, and 24 of the 32 DiT blocks and all 32 heads. Whereas Qwen base scatters attention diffusely across the reference face, \method concentrates attention onto the matching semantic regions in $r$, raising the target cosmetic ROI share from \textbf{39.4\% to 55.7\%} on glitter lips (row~1) and from \textbf{14.3\% to 37.6\%} on under-eye rhinestones (row~2).\looseness=-1

\begin{figure*}[p]
\centering
\includegraphics[width=0.94\textwidth]{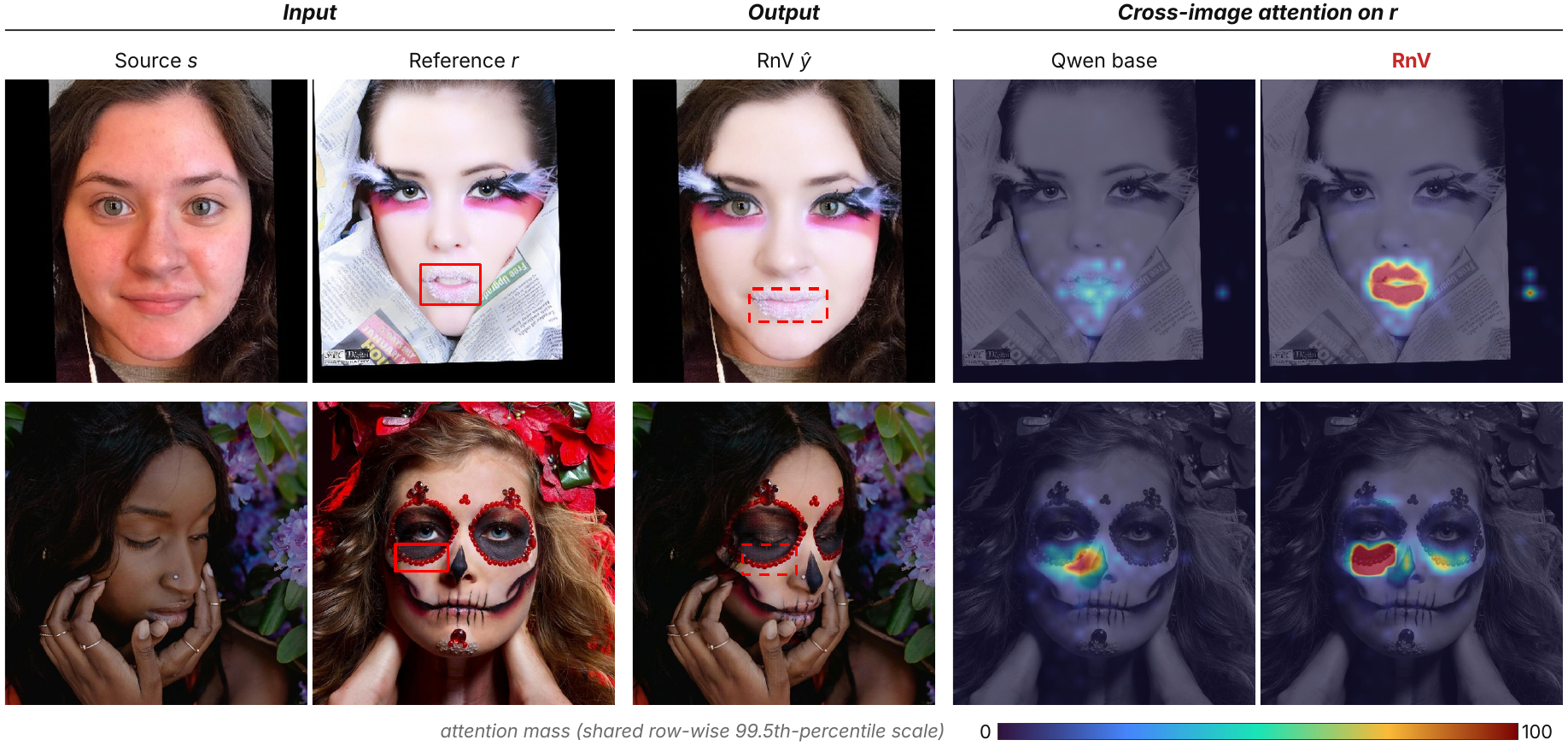}
\caption{\textbf{Cross-image attention from generated cosmetic queries (dashed red box on $\hat{y}$) onto reference tokens $r$ before (Qwen base) and after (\method) training}, averaged across layers 8, 16, and 24 and all 32 heads at $\sigma=1$ (1 NFE) under a shared row-wise 99.5th-percentile color scale (solid red box marks the matching cosmetic ROI on $r$).}
\label{fig:suppl_attention}
\end{figure*}

\subsection{Makeup Removal for Identity Verification}
\label{sec:suppl_demakeup_necessity}

\begin{table*}[!t]
\centering
\footnotesize
\setlength{\tabcolsep}{4.0pt}
\caption{\textbf{Face verification with and without makeup removal across cosmetic intensities.} Each encoder (ArcFace R50~\cite{deng2019arcface} and unseen InsightFace \texttt{buffalo\_l}~\cite{guo2021sample,zhu2021webface260m}) is evaluated at its verification threshold over 330 blind-verified identity-preserving transfers (128 light, 128 heavy, 74 artistic) across a 32-subject gallery (8 bare-faced sources per benchmark) and $10{,}230$ cross-identity negative pairs. Subject-equalized false rejection rates (\%), mean same-person cosine similarities, different-person cosine similarities, and false acceptance rates (\%) are reported.}
\label{tab:suppl_offline_id}
\begin{adjustbox}{max width=\textwidth}
\begin{tabular}{ll cccc c cc}
\toprule
 & & \multicolumn{4}{c}{Same-Person False Reject Rate (\%)\MetricDown} & Same-Person & \multicolumn{2}{c}{Different-Person Negatives ($n=10{,}230$)} \\
\cmidrule(lr){3-6}\cmidrule(lr){7-7}\cmidrule(lr){8-9}
Encoder & Comparison space & Light & Heavy & Artistic & Overall & Mean $\cos$\MetricUp & Mean $\cos$\MetricDown & False Accept (\%)\MetricDown \\
\midrule
\multirow{3}{*}{ArcFace R50}
  & Raw ($\hat{y}$ vs.\ $s$) & 3.13 & 40.63 & 60.68 & 30.42 & 0.7648 & 0.1141 & 0.00 \\
  & \textbf{Output-only removal ($D(\hat{y})$ vs.\ $s$)} & \textbf{0.00} & \textbf{3.13} & \textbf{4.69} & \textbf{1.94} & \textbf{0.8714} & \textbf{0.1172} & \textbf{0.00} \\
  & Bilateral removal ($D(\hat{y})$ vs.\ $D(s)$) & 0.00 & 1.56 & 1.56 & 0.94 & 0.8953 & 0.1171 & 0.00 \\
\midrule
\multirow{3}{*}{\texttt{buffalo\_l}}
  & Raw ($\hat{y}$ vs.\ $s$) & 0.78 & 21.88 & 60.16 & 21.96 & 0.7388 & 0.0083 & 0.00 \\
  & \textbf{Output-only removal ($D(\hat{y})$ vs.\ $s$)} & \textbf{0.00} & \textbf{3.91} & \textbf{10.16} & \textbf{3.68} & \textbf{0.8020} & \textbf{0.0133} & \textbf{0.00} \\
  & Bilateral removal ($D(\hat{y})$ vs.\ $D(s)$) & 0.00 & 2.34 & 3.91 & 1.82 & 0.8363 & 0.0181 & 0.00 \\
\bottomrule
\end{tabular}
\end{adjustbox}
\end{table*}

\begin{figure}[!htb]
\centering
\includegraphics[width=\columnwidth]{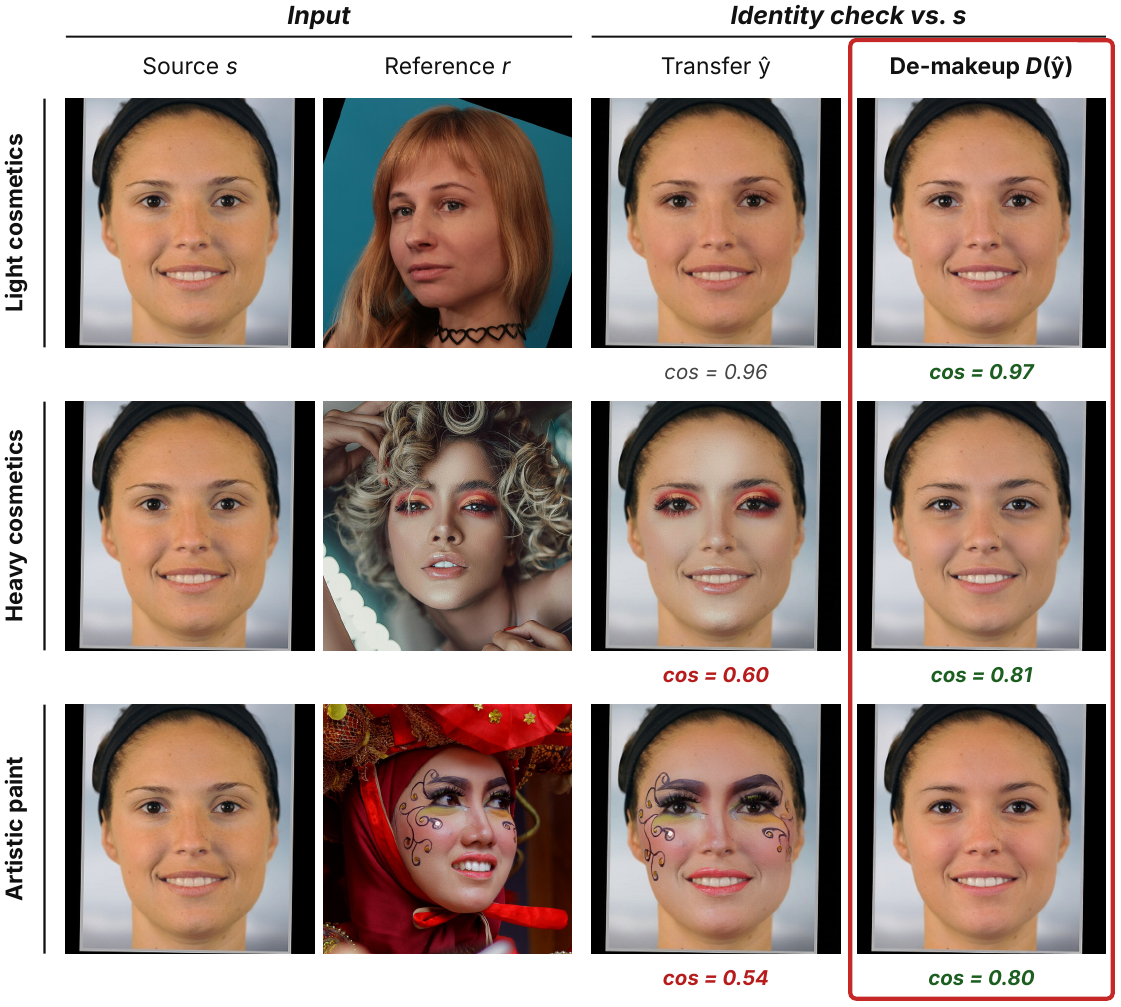}
\caption{\textbf{De-makeup identity verification $(s, r, \hat{y}, D(\hat{y}))$ across light, heavy, and artistic cosmetics on the same source subject.} Numbers beneath $\hat{y}$ and $D(\hat{y})$ denote ArcFace R50 cosine similarity to bare-faced $s$.}
\label{fig:suppl_demakeup_verify}
\end{figure}

Complementing \cref{fig:framework}(a), this experiment examines whether heavy cosmetics cause standard face recognizers to falsely reject identity-preserving transfers, and whether applying the frozen makeup remover $D$ before feature extraction restores reliable verification without inflating cross-identity similarity. We cross a 32-subject bare-faced gallery (8 sources per benchmark) with 12 reference styles spanning light, heavy, and artistic makeup to generate 384 transferred portraits $\hat{y}$. Before makeup removal, an independent blind reviewer labels 330 outputs as unambiguously identity-preserving (128 light, 128 heavy, and 74 artistic, with 0 identity-drifted cases and 54 full-face paint cases where occluded features preclude visual verification). Pairing these 330 verified transfers against all 32 gallery subjects forms 330 same-person positives and $10{,}230$ cross-identity negatives, evaluated with subject-equalized averages in \cref{tab:suppl_offline_id}.

Measured directly between $\hat{y}$ and bare-faced $s$, same-person ArcFace R50~\cite{deng2019arcface} cosine drops from $0.91$ on light makeup to $0.63$ on artistic styles; under a zero-false-accept verification threshold, this falsely rejects \textbf{30.42\%} of identity-preserving outputs overall and \textbf{60.68\%} on artistic styles. Stripping output cosmetics first via the de-makeup output $D(\hat{y})$ in \cref{fig:suppl_demakeup_verify} realigns all three strata to a consistent bare-faced similarity around $0.87$, reducing overall false rejections to \textbf{1.94\%} while maintaining \textbf{0.00\%} false accepts across the $10{,}230$ cross-identity pairs. Evaluated at its corresponding threshold, unseen InsightFace \texttt{buffalo\_l} exhibits the same recovery, reducing overall false rejections from \textbf{21.96\%} to \textbf{3.68\%} with \textbf{0.00\%} false accepts, and bilateral removal $D(\hat{y})$ vs.\ $D(s)$ brings minimal additional change because $s$ is already bare-faced. Makeup removal thus decouples cosmetic intensity from identity verification, allowing a single threshold to supervise diverse styles.\looseness=-1

\subsection{\texorpdfstring{Ablation on Threshold $\tau$ in $\Lsdi$}{Ablation on Threshold tau in L\_sdi}}
\label{sec:suppl_tau_ablation}

\begin{table}[!htb]
\centering
\footnotesize
\setlength{\tabcolsep}{3.6pt}
\caption{\textbf{Ablation on identity threshold $\tau$ in $\Lsdi$ across the four benchmarks.} Active (\%) denotes the share of training pairs near convergence that trigger nonzero $\Lsdi$ gradients ($\mathrm{sim}(\hat{y},s)<\tau$). ArcFace reports raw cosine similarity $\cos(\phi(\hat{y}),\phi(s))$ without makeup removal.}
\label{tab:suppl_tau_sweep}
\begin{adjustbox}{max width=\columnwidth}
\begin{tabular}{l c cccccc}
\toprule
Threshold ($\tau$) & Active (\%) & \MSimG\MetricUp & \MSimQ\MetricUp & \IDSimG\MetricUp & \IDSimQ\MetricUp & ArcFace\MetricUp & L2-M\MetricDown \\
\midrule
$\tau = 0.4$ & 11.3 & 8.82 & 8.57 & 5.60 & 8.61 & 0.3252 & 8.80 \\
$\tau = 0.5$ & 8.0 & 8.93 & 8.48 & 8.04 & 8.95 & 0.5166 & 4.56 \\
$\tau = 0.6$ & 8.4 & 9.04 & 8.58 & 8.30 & 8.94 & 0.5642 & 4.43 \\
\textbf{$\tau = 0.7$ (Ours)} & \textbf{7.6} & \textbf{9.28} & \textbf{8.51} & \textbf{9.32} & \textbf{9.14} & \textbf{0.7063} & \textbf{3.72} \\
$\tau = 0.8$ & 4.0 & 9.11 & 8.43 & 9.37 & 9.15 & 0.7733 & 4.72 \\
$\tau = 0.9$ & 6.1 & 8.64 & 7.88 & 9.73 & 9.29 & 0.8744 & 4.21 \\
\bottomrule
\end{tabular}
\end{adjustbox}
\end{table}

\begin{figure*}[!t]
\centering
\includegraphics[width=\textwidth]{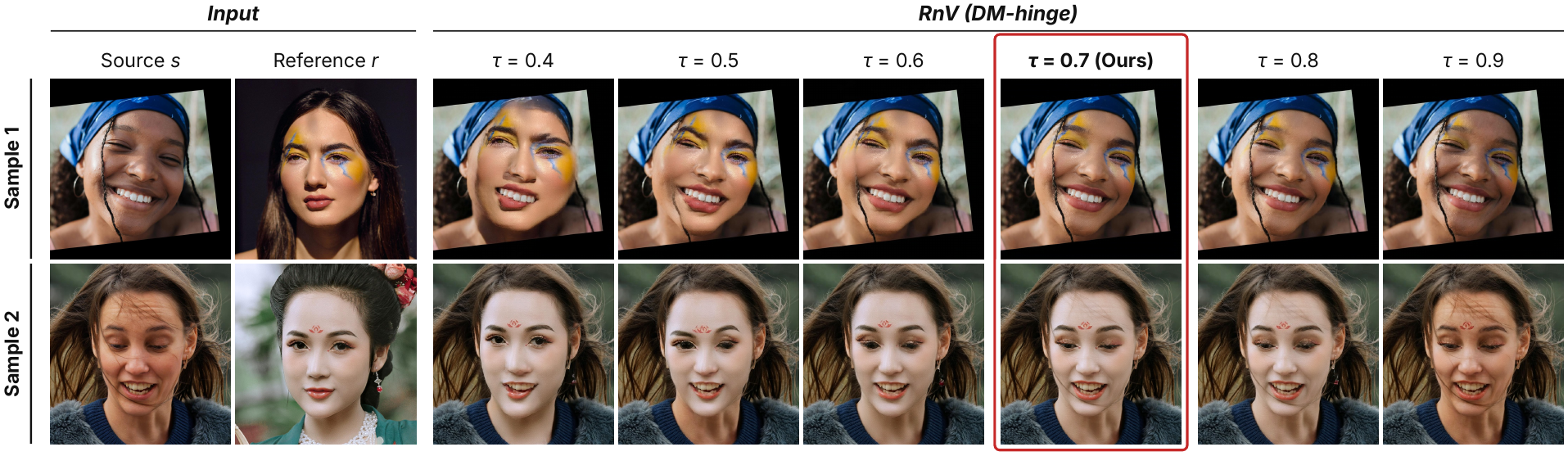}
\caption{\textbf{Visual comparison across identity thresholds $\tau \in \{0.4, 0.5, 0.6, 0.7, 0.8, 0.9\}$ in $\Lsdi$.} Red box marks the default setting ($\tau=0.7$).}
\label{fig:suppl_tau_visual}
\end{figure*}

\begin{figure}[!htb]
\centering
\includegraphics[width=\columnwidth]{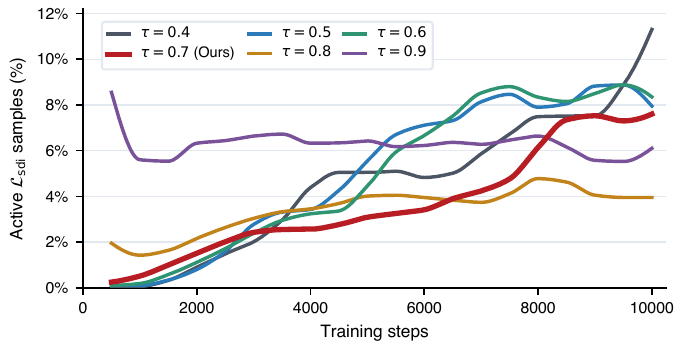}
\caption{\textbf{Sample-wise $\Lsdi$ activation rate over training} across identity thresholds $\tau\in[0.4,0.9]$ (share of training pairs satisfying $\mathrm{sim}(\hat{y},s)<\tau$).}
\label{fig:suppl_tau_activation}
\end{figure}

\Cref{tab:suppl_tau_sweep,fig:suppl_tau_visual} evaluate the identity threshold $\tau \in \{0.4, 0.5, 0.6, 0.7, 0.8, 0.9\}$ in the Selective De-Makeup Identity loss $\Lsdi$ under unit weights ($\lambda_{\mathrm{lp}}=\lambdasdi=1$). Varying $\tau$ governs a smooth trade-off between identity anchoring and cosmetic freedom: smaller values relax identity anchoring, where $\tau=0.4$ causes noticeable facial and expression blending toward $r$ and $\tau \in \{0.5, 0.6\}$ still leave mild shifts in eye openness and complexion on challenging pairs (\cref{fig:suppl_tau_visual}); larger values tighten the pull toward bare-faced $s$, where $\tau=0.8$ begins to soften heavy cheek paint and pale foundation and $\tau=0.9$ attenuates bold cosmetics more visibly. Overall makeup scores vary smoothly across $\tau \in [0.5, 0.8]$ without abrupt collapse, and $\tau=0.7$ strikes the cleanest balance between preserving source facial structure and rendering full cosmetics.

\Cref{fig:suppl_tau_activation} tracks the $\Lsdi$ activation rate across the separate training runs for each $\tau$. Because an overly loose threshold ($\tau=0.4$) leaves $\mathcal{L}_{\mathrm{rec}}$ nearly unconstrained early on, the generator drifts progressively toward reference facial features ($\IDSimG=5.60$ in \cref{tab:suppl_tau_sweep}) until more pairs eventually hit the $\tau=0.4$ floor (\textbf{11.3\%} at 10K). By contrast, $\tau \geq 0.7$ anchors source geometry early and plateaus at \textbf{4.0--7.6\%} (\textbf{7.6\%} at $\tau=0.7$), intervening on demand only when challenging pairs cross $\tau$ while leaving nearly $90\%$ of pairs free of identity-gradient interference.

\subsection{\texorpdfstring{Ablation on Continuous Identity Weight $\lambdasdi$}{Ablation on Continuous Identity Weight lambda\_sdi}}
\label{sec:suppl_sdi_ablation}

{\setlength{\intextsep}{6pt}%
\begin{table}[!htb]
\centering
\footnotesize
\setlength{\tabcolsep}{2.4pt}
\caption{\textbf{Ablation on continuous identity weight $\lambdasdi$ (DM-cont) across the four benchmarks.} Unit-weight rows follow \cref{tab:identity_ablation}, and the bottom row lists default \method ($\tau=0.7$, $\lambdasdi=1$).}
\label{tab:suppl_loss_sweep}
\begin{adjustbox}{max width=\columnwidth}
\begin{tabular}{ll cc cccccc}
\toprule
Variant & Setting & DM & Hinge & \MSimG\MetricUp & \MSimQ\MetricUp & \IDSimG\MetricUp & \IDSimQ\MetricUp & ArcFace\MetricUp & L2-M\MetricDown \\
\midrule
Direct-cont & $\lambdasdi = 1.00$ & $\times$ & $\times$ & 0.61 & 1.07 & 9.99 & 9.96 & 0.9760 & 3.72 \\
\midrule
\multirow{4}{*}{DM-cont}
  & $\lambdasdi = 0.02$ & $\checkmark$ & $\times$ & 9.24 & 8.70 & 6.25 & 8.68 & 0.3487 & 4.40 \\
  & $\lambdasdi = 0.10$ & $\checkmark$ & $\times$ & 8.64 & 7.83 & 9.67 & 9.26 & 0.8487 & 4.29 \\
  & $\lambdasdi = 0.30$ & $\checkmark$ & $\times$ & 0.92 & 1.06 & 10.00 & 9.96 & 0.9739 & 4.07 \\
  & $\lambdasdi = 1.00$ & $\checkmark$ & $\times$ & 0.62 & 1.09 & 10.00 & 9.95 & 0.9737 & 3.95 \\
\midrule
\textbf{DM-hinge (\method)} & \textbf{$\tau = 0.7,\ \lambdasdi = 1$} & $\checkmark$ & $\checkmark$ & \textbf{9.28} & \textbf{8.51} & \textbf{9.32} & \textbf{9.14} & \textbf{0.7063} & \textbf{3.72} \\
\bottomrule
\end{tabular}
\end{adjustbox}
\end{table}
\begin{figure}[!htb]
\centering
\includegraphics[width=\columnwidth]{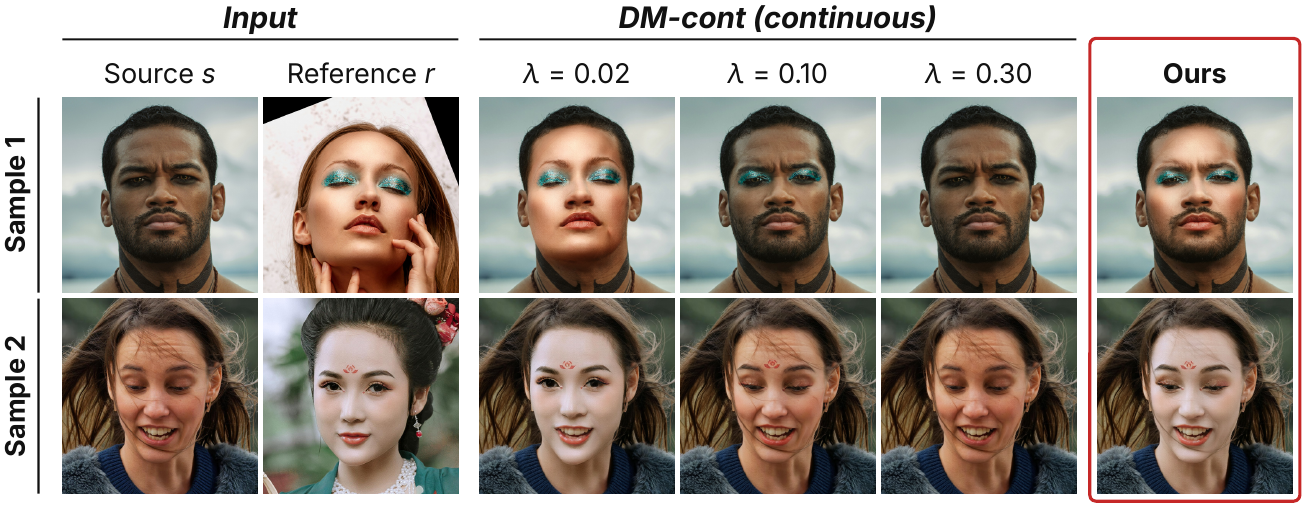}
\caption{\textbf{Visual comparison of continuous identity weighting (DM-cont, $\lambdasdi \in \{0.02, 0.10, 0.30\}$) against hinge-gated \method ($\tau=0.7$, $\lambdasdi=1$).}}
\label{fig:suppl_loss_visual}
\end{figure}%
}

\begin{figure*}[!t]
\centering
\includegraphics[width=\textwidth]{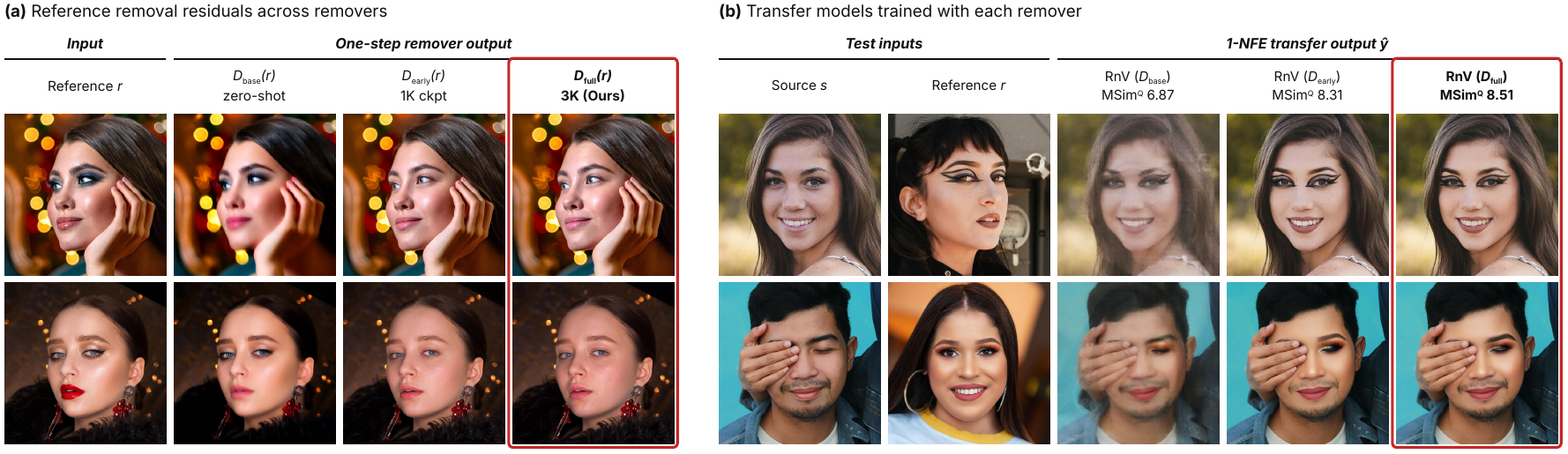}
\caption{\textbf{Visual comparison across makeup removers $D_{\mathrm{base}}$ (zero-shot), $D_{\mathrm{early}}$ (1K updates), and $D_{\mathrm{full}}$ (3K updates).} \textbf{(a)}~One-step de-makeup outputs $D(r)$ on heavy references. \textbf{(b)}~Downstream 1-NFE transfer outputs $\hat{y}$ from generators trained with each remover.}
\label{fig:suppl_remover_visual}
\end{figure*}

By gating identity gradients through the cosine threshold $\tau$, \method operates under unit weights ($\lambda_{\mathrm{lp}}=\lambdasdi=1$) without tuning loss-balancing coefficients. To test whether unthresholded continuous de-makeup supervision (DM-cont, replacing the hinge in Eq.~\eqref{eq:sdi_loss} with $1-\mathrm{sim}(\hat{y},s)$) can reach a comparable trade-off by lowering its weight, \cref{tab:suppl_loss_sweep,fig:suppl_loss_visual} sweep $\lambdasdi \in \{0.02, 0.10, 0.30, 1.00\}$. Because unthresholded gradients in DM-cont pull every output toward the bare-faced source $s$ even when identity is already preserved, setting $\lambdasdi \geq 0.30$ without the hinge reverts outputs to nearly unedited sources, while $\lambdasdi = 0.10$ washes out foundation, highlight, and lip pigment; conversely, lowering $\lambdasdi$ to $0.02$ retains heavy cosmetics at the cost of severe identity drift toward $r$. Selective hinge gating intervenes only on boundary-violating pairs, preserving both source identity and full cosmetics without weight tuning.

\subsection{\texorpdfstring{Sensitivity to the Makeup Remover $D$}{Sensitivity to the Makeup Remover D}}
\label{sec:suppl_remover_id}

\begin{table}[!t]
\centering
\footnotesize
\setlength{\tabcolsep}{2.6pt}
\caption{\textbf{Sensitivity of \method to makeup remover $D$ across the four benchmarks.} $D_{\mathrm{base}}$ uses zero-shot one-step Qwen-Image-2.1 Base without de-makeup LoRA; $D_{\mathrm{early}}$ uses the 1K-update remover checkpoint; $D_{\mathrm{full}}$ is the default 3K-update remover.}
\label{tab:suppl_remover_ablation}
\begin{adjustbox}{max width=\columnwidth}
\begin{tabular}{ll cccccc}
\toprule
Remover & De-makeup LoRA & \MSimG\MetricUp & \MSimQ\MetricUp & \IDSimG\MetricUp & \IDSimQ\MetricUp & ArcFace\MetricUp & L2-M\MetricDown \\
\midrule
$D_{\mathrm{base}}$ & Zero-shot (no LoRA) & 7.40 & 6.87 & 9.29 & 9.11 & 0.7681 & 17.80 \\
$D_{\mathrm{early}}$ & 610 pairs (1K ckpt) & 9.00 & 8.31 & 9.35 & 9.18 & 0.7311 & 5.22 \\
\textbf{$D_{\mathrm{full}}$ (Ours)} & \textbf{610 pairs (3K ckpt)} & \textbf{9.28} & \textbf{8.51} & \textbf{9.32} & \textbf{9.14} & \textbf{0.7063} & \textbf{3.72} \\
\bottomrule
\end{tabular}
\end{adjustbox}
\end{table}

\Cref{tab:suppl_remover_ablation,fig:suppl_remover_visual} evaluate how the frozen makeup remover $D$ affects downstream generator training across zero-shot Qwen-Image-2.1 Base ($D_{\mathrm{base}}$), an early 1,000-update checkpoint ($D_{\mathrm{early}}$), and the default 3,000-update remover ($D_{\mathrm{full}}$). Without de-makeup fine-tuning, $D_{\mathrm{base}}(r)$ retains heavy eye and lip pigments and alters background smoothness in \cref{fig:suppl_remover_visual}(a), creating residual shortcuts in $T_\theta(D(r),\hat{y})\approx r$ that degrade transfer to washed-out cosmetics and high background error. Once $D_{\mathrm{early}}$ strips primary pigments at 1,000 updates, downstream transfer already recovers strong makeup fidelity despite minor eye and lip tint, while 3,000 updates ($D_{\mathrm{full}}$) further refine bare-skin realism and background preservation. Thus, \method requires $D$ to strip dominant cosmetic pigments so as to prevent reconstruction shortcuts, yet remains robust to mild removal residuals without demanding pixel-perfect de-makeup.

\section{Extended Evaluations and Identity Analysis}
\label{sec:suppl_quant_eval}

\subsection{Per-Dataset Quantitative Comparison}
\label{sec:suppl_per_dataset_sec}

\begin{table*}[!t]
\centering
\scriptsize
\setlength{\tabcolsep}{2.7pt}
\caption{\textbf{Per-dataset quantitative comparison across MT, MT-Wild, LADN, and MF2K} (100 disjoint cross-identity test pairs per benchmark). Best and second-best results are in \textcolor{red}{red} and \textcolor{blue}{blue}.}
\label{tab:suppl_per_dataset}
\begin{adjustbox}{max width=\textwidth}
\begin{tabular}{ll ccccccc ccccccc}
\toprule
& & \multicolumn{7}{c}{\textbf{MT}~\cite{li2018beautygan}} & \multicolumn{7}{c}{\textbf{MT-Wild}~\cite{jiang2020psgan,liu2021psgan++}} \\
\cmidrule(lr){3-9}\cmidrule(lr){10-16}
Type & Method & \MSimG\MetricUp & \MSimQ\MetricUp & CLIP-I\MetricUp & DINO-I\MetricUp & \IDSimG\MetricUp & \IDSimQ\MetricUp & L2-M\MetricDown & \MSimG\MetricUp & \MSimQ\MetricUp & CLIP-I\MetricUp & DINO-I\MetricUp & \IDSimG\MetricUp & \IDSimQ\MetricUp & L2-M\MetricDown \\
\midrule
\multirow{3}{*}{GAN}
  & EleGANt~\cite{yang2022elegant} & 7.80 & 5.94 & 0.9417 & 0.6768 & 9.45 & 9.46 & 34.95 & 6.15 & 4.70 & 0.9438 & 0.6702 & 9.43 & 9.40 & 44.30 \\
  & PSGAN~\cite{jiang2020psgan} & 7.00 & 6.16 & 0.9408 & 0.6806 & 9.43 & 9.44 & 31.06 & 4.38 & 3.19 & 0.9423 & 0.6454 & 9.50 & 9.43 & 42.65 \\
  & CSD-MT~\cite{sun2024content} & 7.30 & 6.00 & 0.9431 & 0.6895 & 9.42 & 9.36 & 4.51 & 6.30 & 5.28 & 0.9490 & 0.6785 & 9.39 & 9.08 & \textcolor{blue}{3.63} \\
\midrule
\multirow{7}{*}{Diffusion}
  & SHMT~\cite{sun2024shmt} & 6.80 & 5.38 & 0.9388 & 0.6679 & 9.34 & 9.36 & 6.34 & 3.54 & 2.97 & 0.9411 & 0.6340 & 9.42 & 9.32 & 8.53 \\
  & MAD~\cite{ruan2025mad} & 7.69 & 6.05 & 0.9490 & 0.6940 & 9.03 & 9.36 & \textcolor{red}{1.70} & 5.06 & 3.49 & 0.9450 & 0.6503 & 8.19 & 8.41 & \textcolor{red}{0.89} \\
  & StableMakeup~\cite{zhang2025stablemakeup} & 8.64 & \textcolor{blue}{8.27} & \textcolor{red}{0.9603} & \textcolor{red}{0.7515} & 7.28 & 8.91 & 9.55 & 8.51 & \textcolor{blue}{8.14} & \textcolor{red}{0.9688} & \textcolor{red}{0.7844} & 7.54 & 8.96 & 10.01 \\
  & FLUX-Makeup~\cite{zhu2025flux} & 5.68 & 5.38 & 0.9418 & 0.6578 & \textcolor{red}{9.66} & \textcolor{red}{9.52} & 5.54 & 3.19 & 3.26 & 0.9499 & 0.6540 & \textcolor{red}{9.77} & \textcolor{red}{9.63} & 5.84 \\
  & FRAM~\cite{Gao_2026_CVPR} & 8.19 & 7.08 & 0.9503 & 0.7060 & 9.05 & 9.31 & 5.08 & 8.04 & 7.58 & 0.9626 & 0.7383 & 8.76 & 9.18 & 5.66 \\
  & MagicMakeup~\cite{wang2026magicmakeup} & 8.01 & 6.95 & 0.9439 & 0.6759 & 9.27 & \textcolor{blue}{9.47} & 3.98 & 6.12 & 5.73 & 0.9503 & 0.6686 & 9.50 & \textcolor{blue}{9.57} & 4.37 \\
  & ART~\cite{10.1007/978-3-032-37026-6_14} & 8.76 & 8.15 & 0.9491 & 0.6892 & \textcolor{blue}{9.51} & 9.46 & 3.94 & 8.21 & 7.52 & 0.9574 & 0.7160 & \textcolor{blue}{9.58} & 9.43 & 4.42 \\
\midrule
\multirow{2}{*}{Commercial}
  & Nano Banana Pro~\cite{nanobananapro} & 8.63 & 8.01 & 0.9546 & 0.7110 & 9.15 & 9.38 & 9.98 & 8.77 & 7.65 & \textcolor{blue}{0.9659} & \textcolor{blue}{0.7652} & 8.73 & 9.25 & 10.38 \\
  & GPT-Image-2.6~\cite{gptimage26} & \textcolor{blue}{9.12} & 7.66 & \textcolor{blue}{0.9579} & 0.7191 & 9.42 & 9.45 & 17.15 & \textcolor{red}{9.19} & 7.95 & 0.9642 & 0.7387 & 9.50 & 9.42 & 16.11 \\
\midrule
\multicolumn{2}{l}{\textbf{\method (Ours)}} & \textcolor{red}{9.22} & \textcolor{red}{8.33} & 0.9546 & \textcolor{blue}{0.7221} & 9.28 & 9.36 & \textcolor{blue}{3.64} & \textcolor{red}{9.19} & \textcolor{red}{8.20} & 0.9639 & 0.7497 & 9.45 & 9.30 & 3.80 \\
\midrule[\heavyrulewidth]
& & \multicolumn{7}{c}{\textbf{LADN}~\cite{gu2019ladn}} & \multicolumn{7}{c}{\textbf{MF2K}~\cite{10.1007/978-3-032-37026-6_14}} \\
\cmidrule(lr){3-9}\cmidrule(lr){10-16}
Type & Method & \MSimG\MetricUp & \MSimQ\MetricUp & CLIP-I\MetricUp & DINO-I\MetricUp & \IDSimG\MetricUp & \IDSimQ\MetricUp & L2-M\MetricDown & \MSimG\MetricUp & \MSimQ\MetricUp & CLIP-I\MetricUp & DINO-I\MetricUp & \IDSimG\MetricUp & \IDSimQ\MetricUp & L2-M\MetricDown \\
\midrule
\multirow{3}{*}{GAN}
  & EleGANt~\cite{yang2022elegant} & 6.39 & 5.07 & 0.9503 & 0.6876 & 9.46 & \textcolor{blue}{9.39} & 20.34 & 4.13 & 2.07 & 0.9508 & 0.5529 & 9.28 & \textcolor{blue}{9.20} & 48.88 \\
  & PSGAN~\cite{jiang2020psgan} & 4.77 & 3.47 & 0.9464 & 0.6829 & 9.42 & \textcolor{red}{9.40} & 17.32 & 2.74 & 0.83 & 0.9486 & 0.5437 & 9.20 & \textcolor{red}{9.34} & 45.23 \\
  & CSD-MT~\cite{sun2024content} & 6.64 & 6.42 & 0.9530 & 0.7075 & 9.38 & 9.11 & \textcolor{blue}{3.16} & 4.74 & 4.32 & 0.9541 & 0.5867 & 9.18 & 8.81 & 4.21 \\
\midrule
\multirow{7}{*}{Diffusion}
  & SHMT~\cite{sun2024shmt} & 5.71 & 5.13 & 0.9459 & 0.6782 & 9.33 & 9.32 & 5.57 & 3.90 & 2.95 & 0.9500 & 0.5638 & 8.73 & 8.98 & 6.71 \\
  & MAD~\cite{ruan2025mad} & 4.89 & 4.37 & 0.9478 & 0.6800 & 8.03 & 8.27 & \textcolor{red}{1.87} & 3.18 & 1.82 & 0.9513 & 0.5810 & 7.60 & 7.83 & \textcolor{red}{1.68} \\
  & StableMakeup~\cite{zhang2025stablemakeup} & 8.14 & 8.38 & \textcolor{red}{0.9688} & \textcolor{red}{0.7802} & 7.04 & 8.49 & 8.91 & 7.05 & 7.17 & \textcolor{red}{0.9673} & \textcolor{red}{0.6661} & 7.23 & 8.43 & 9.33 \\
  & FLUX-Makeup~\cite{zhu2025flux} & 5.78 & 6.28 & 0.9540 & 0.7022 & \textcolor{red}{9.59} & 9.21 & 4.71 & 4.95 & 4.73 & 0.9602 & 0.6164 & 9.31 & 8.88 & 5.84 \\
  & FRAM~\cite{Gao_2026_CVPR} & 7.62 & 7.73 & 0.9621 & 0.7363 & 8.83 & 8.91 & 4.39 & 6.47 & 6.77 & 0.9636 & 0.6341 & 8.60 & 8.82 & 5.60 \\
  & MagicMakeup~\cite{wang2026magicmakeup} & 8.72 & 8.50 & 0.9603 & 0.7338 & 8.62 & 8.94 & 4.20 & 7.95 & 7.51 & 0.9612 & 0.6233 & 9.31 & 9.00 & 4.37 \\
  & ART~\cite{10.1007/978-3-032-37026-6_14} & 8.87 & 8.57 & 0.9598 & 0.7310 & \textcolor{blue}{9.57} & 9.14 & 3.54 & 9.02 & 8.41 & 0.9628 & 0.6346 & \textcolor{blue}{9.57} & 9.03 & 4.31 \\
\midrule
\multirow{2}{*}{Commercial}
  & Nano Banana Pro~\cite{nanobananapro} & 8.50 & 8.17 & 0.9605 & 0.7341 & 9.11 & 9.07 & 38.40 & 8.21 & 7.90 & 0.9626 & 0.6344 & 9.17 & 8.92 & 13.27 \\
  & GPT-Image-2.6~\cite{gptimage26} & \textcolor{blue}{9.25} & \textcolor{blue}{8.65} & 0.9641 & 0.7426 & 9.36 & 9.19 & 25.58 & \textcolor{red}{9.33} & \textcolor{blue}{8.53} & 0.9636 & 0.6377 & \textcolor{red}{9.67} & 9.15 & 12.01 \\
\midrule
\multicolumn{2}{l}{\textbf{\method (Ours)}} & \textcolor{red}{9.40} & \textcolor{red}{8.87} & \textcolor{blue}{0.9645} & \textcolor{blue}{0.7502} & 9.19 & 9.01 & 3.27 & \textcolor{blue}{9.31} & \textcolor{red}{8.63} & \textcolor{blue}{0.9650} & \textcolor{blue}{0.6480} & 9.37 & 8.91 & \textcolor{blue}{4.17} \\
\bottomrule
\end{tabular}
\end{adjustbox}
\end{table*}

\Cref{tab:suppl_per_dataset} presents the per-benchmark breakdown corresponding to \cref{tab:main_comparison} across MT, MT-Wild, LADN, and MF2K (100 disjoint cross-identity pairs per dataset). On aligned frontal portraits with light daily makeup in MT, most baselines achieve reasonable makeup transfer, whereas on unconstrained poses in MT-Wild and heavy or artistic cosmetics in LADN and MF2K, $256^2$ GAN and early diffusion baselines degrade sharply while ART, GPT-Image-2.6, and \method sustain strong makeup fidelity across all four benchmarks. Consistent with \cref{tab:main_comparison}, StableMakeup attains the highest CLIP-I and DINO-I on every dataset due to reference facial leakage, which simultaneously yields the lowest $\IDSimG$ across all four benchmarks; conversely, under-transferring baselines retain high identity scores by leaving bare skin largely unchanged, while ART, GPT-Image-2.6, and \method preserve high identity consistency alongside strong cosmetic transfer. For non-facial preservation, mask-enforced MAD achieves the lowest L2-M at the cost of weak makeup transfer, \method maintains low L2-M ($3.27\text{--}4.17$) across all benchmarks without test-time masks, and commercial editors incur larger background modifications, particularly on LADN crops.

\subsection{Statistical Significance and External VLMs}
\label{sec:suppl_stats_ext_vlm}

\begin{table*}[!t]
\centering
\footnotesize
\setlength{\tabcolsep}{5.2pt}
\caption{\textbf{Bootstrap 95\% confidence intervals and Holm-adjusted paired Wilcoxon signed-rank tests across the four benchmarks.} Intervals use 10,000 dataset-stratified bootstrap resamples. Two-sided $p$-values test \method against each baseline with Holm step-down adjustment across the 12 baseline comparisons per metric; best and second-best makeup means are marked in \textcolor{red}{red} and \textcolor{blue}{blue}.}
\label{tab:suppl_ci_wilcoxon}
\begin{adjustbox}{max width=\textwidth}
\begin{tabular}{l cc cc cc}
\toprule
 & \multicolumn{2}{c}{Gemini 4 Hydrogen~\cite{gemini3pro} [95\% CI]} & \multicolumn{2}{c}{Qwen2.5-VL-72B~\cite{bai2025qwen25vltechnicalreport} [95\% CI]} & \multicolumn{2}{c}{Holm Wilcoxon $p$ (vs.\ \method)} \\
\cmidrule(lr){2-3}\cmidrule(lr){4-5}\cmidrule(lr){6-7}
Method & \MSimG\MetricUp & \IDSimG\MetricUp & \MSimQ\MetricUp & \IDSimQ\MetricUp & $p$ (\MSimG) & $p$ (\MSimQ) \\
\midrule
EleGANt~\cite{yang2022elegant} & 6.12 [5.95, 6.28] & 9.40 [9.36, 9.44] & 4.44 [4.18, 4.71] & 9.36 [9.33, 9.39] & $< 10^{-4}$ & $< 10^{-4}$ \\
PSGAN~\cite{jiang2020psgan} & 4.72 [4.55, 4.89] & 9.39 [9.35, 9.42] & 3.41 [3.17, 3.66] & 9.40 [9.37, 9.43] & $< 10^{-4}$ & $< 10^{-4}$ \\
CSD-MT~\cite{sun2024content} & 6.24 [6.10, 6.38] & 9.34 [9.29, 9.39] & 5.50 [5.25, 5.76] & 9.09 [9.02, 9.15] & $< 10^{-4}$ & $< 10^{-4}$ \\
SHMT~\cite{sun2024shmt} & 4.99 [4.80, 5.17] & 9.20 [9.13, 9.27] & 4.11 [3.83, 4.38] & 9.24 [9.17, 9.30] & $< 10^{-4}$ & $< 10^{-4}$ \\
MAD~\cite{ruan2025mad} & 5.20 [5.07, 5.33] & 8.21 [8.12, 8.31] & 3.93 [3.68, 4.18] & 8.46 [8.39, 8.53] & $< 10^{-4}$ & $< 10^{-4}$ \\
StableMakeup~\cite{zhang2025stablemakeup} & 8.08 [7.98, 8.19] & 7.27 [7.09, 7.44] & 7.99 [7.82, 8.14] & 8.70 [8.58, 8.79] & $< 10^{-4}$ & $< 10^{-4}$ \\
FLUX-Makeup~\cite{zhu2025flux} & 4.90 [4.70, 5.10] & 9.58 [9.52, 9.64] & 4.91 [4.63, 5.19] & 9.31 [9.26, 9.35] & $< 10^{-4}$ & $< 10^{-4}$ \\
FRAM~\cite{Gao_2026_CVPR} & 7.58 [7.45, 7.71] & 8.81 [8.69, 8.92] & 7.29 [7.09, 7.48] & 9.05 [8.97, 9.13] & $< 10^{-4}$ & $< 10^{-4}$ \\
MagicMakeup~\cite{wang2026magicmakeup} & 7.70 [7.55, 7.84] & 9.17 [9.07, 9.26] & 7.17 [6.97, 7.36] & 9.24 [9.18, 9.29] & $< 10^{-4}$ & $< 10^{-4}$ \\
ART~\cite{10.1007/978-3-032-37026-6_14} & 8.71 [8.64, 8.79] & 9.56 [9.51, 9.60] & 8.16 [8.03, 8.29] & 9.26 [9.22, 9.31] & $< 10^{-4}$ & $< 10^{-4}$ \\
Nano Banana Pro~\cite{nanobananapro} & 8.52 [8.45, 8.59] & 9.04 [8.91, 9.16] & 7.93 [7.76, 8.10] & 9.15 [9.10, 9.20] & $< 10^{-4}$ & $< 10^{-4}$ \\
GPT-Image-2.6~\cite{gptimage26} & \textcolor{blue}{9.22} [9.20, 9.25] & 9.49 [9.45, 9.53] & \textcolor{blue}{8.20} [8.06, 8.33] & 9.30 [9.26, 9.34] & $0.0015$ & $< 10^{-4}$ \\
\midrule
\textbf{\method (Ours)} & \textcolor{red}{\textbf{9.28}} [9.24, 9.31] & \textbf{9.32} [9.26, 9.38] & \textcolor{red}{\textbf{8.51}} [8.42, 8.59] & \textbf{9.14} [9.10, 9.19] & -- & -- \\
\bottomrule
\end{tabular}
\end{adjustbox}
\end{table*}

\begin{table}[!htb]
\centering
\footnotesize
\setlength{\tabcolsep}{4.8pt}
\caption{\textbf{Independent open-weights VLM evaluation across the four benchmarks.} MiniCPM-V 4.7~\cite{minicpmv47} and Gemma 4 31B~\cite{gemma4} evaluate all outputs under the VLM rubrics in \cref{fig:suppl_rubric_ui}. Best and second-best makeup scores are in \textcolor{red}{red} and \textcolor{blue}{blue}.}
\label{tab:suppl_external_vlms}
\begin{adjustbox}{max width=\columnwidth}
\begin{tabular}{l cc cc}
\toprule
 & \multicolumn{2}{c}{MiniCPM-V 4.7~\cite{minicpmv47}} & \multicolumn{2}{c}{Gemma 4 31B~\cite{gemma4}} \\
\cmidrule(lr){2-3}\cmidrule(lr){4-5}
Method & $\mathrm{MSim}$\MetricUp & $\mathrm{IDSim}$\MetricUp & $\mathrm{MSim}$\MetricUp & $\mathrm{IDSim}$\MetricUp \\
\midrule
EleGANt~\cite{yang2022elegant} & 5.37 & 9.40 & 5.35 & 9.69 \\
PSGAN~\cite{jiang2020psgan} & 3.98 & 9.38 & 4.08 & 9.67 \\
CSD-MT~\cite{sun2024content} & 5.83 & 9.30 & 5.69 & 9.25 \\
\midrule
SHMT~\cite{sun2024shmt} & 4.36 & 9.33 & 4.39 & 9.37 \\
MAD~\cite{ruan2025mad} & 4.86 & 8.68 & 4.39 & 8.15 \\
StableMakeup~\cite{zhang2025stablemakeup} & 8.19 & 9.08 & 8.28 & 9.49 \\
FLUX-Makeup~\cite{zhu2025flux} & 5.65 & 9.45 & 4.96 & 9.87 \\
FRAM~\cite{Gao_2026_CVPR} & 7.26 & 9.27 & 7.23 & 9.74 \\
MagicMakeup~\cite{wang2026magicmakeup} & 7.24 & 9.45 & 6.82 & 9.89 \\
ART~\cite{10.1007/978-3-032-37026-6_14} & 8.13 & 9.46 & 8.24 & 9.97 \\
\midrule
Nano Banana Pro~\cite{nanobananapro} & 8.27 & 9.36 & 8.74 & 9.90 \\
GPT-Image-2.6~\cite{gptimage26} & \textcolor{red}{8.46} & 9.43 & \textcolor{red}{9.07} & 9.99 \\
\midrule
\textbf{\method (Ours)} & \textcolor{blue}{\textbf{8.43}} & \textbf{9.39} & \textcolor{blue}{\textbf{8.82}} & \textbf{9.96} \\
\bottomrule
\end{tabular}
\end{adjustbox}
\end{table}

\Cref{tab:suppl_ci_wilcoxon} reports dataset-stratified 95\% bootstrap confidence intervals (10,000 resamples) and Holm-adjusted two-sided paired Wilcoxon $p$-values across all 12 baseline comparisons. Under both primary evaluators, \method's makeup fidelity improvements are statistically significant against every baseline, including ART ($p < 10^{-4}$ on both evaluators) and GPT-Image-2.6 ($p = 0.0015$ on $\MSimG$, $p < 10^{-4}$ on $\MSimQ$).\looseness=-1

To examine generalization to independent third-party open-weights VLMs, \cref{tab:suppl_external_vlms} evaluates all 13 methods with MiniCPM-V 4.7~\cite{minicpmv47} (\texttt{openbmb/\allowbreak MiniCPM-V-4.7-\allowbreak 35B-A3B}) and Gemma 4~\cite{gemma4} (\texttt{google/\allowbreak gemma-4-\allowbreak 31B-it}). Both evaluators place \method ahead of all dedicated makeup transfer baselines as well as Nano Banana Pro, second overall behind GPT-Image-2.6.

\subsection{Identity Analysis Across Makeup Intensities}
\label{sec:suppl_id_analysis}

To analyze how cosmetic coverage affects raw face-recognition features versus perceived identity, \cref{tab:suppl_id_stratified} evaluates all methods across MT (light), LADN (heavy), and MF2K (artistic) using VLM judgments alongside two unseen face recognizers, AdaFace~\cite{kim2022adaface} and InsightFace \texttt{buffalo\_l}~\cite{guo2021sample,zhu2021webface260m}, applied directly to unedited outputs $\hat{y}$ without our remover $D$. Two distinct patterns emerge: baselines that under-transfer cosmetics (such as FLUX-Makeup, SHMT, and PSGAN) leave bare skin largely intact and retain high raw cosines despite $<2\%$ joint pass rates ($\MSimG\geq 9.0 \land \IDSimG\geq 8.5$), whereas reference-face leakage in StableMakeup lowers both raw cosines and $\IDSimG$. By contrast, strong makeup-transferring methods (ART, \method, and GPT-Image-2.6) maintain high perceptual identity consistency across all three benchmarks, while their raw recognition cosines drop substantially from light to artistic styles as foundation, contouring, and face paint cover larger facial areas. Across the four benchmarks, \method achieves a \textbf{93.5\%} identity pass rate ($\IDSimG\geq 8.5$) and an \textbf{87.8\%} joint makeup--identity pass rate, compared with 60.5\% for ART and 95.2\% for GPT-Image-2.6.

\begin{table*}[!t]
\centering
\scriptsize
\setlength{\tabcolsep}{2.8pt}
\caption{\textbf{Identity consistency analysis across light (MT, $n=100$), heavy (LADN, $n=100$), and artistic (MF2K, $n=100$) cosmetics with unseen face-recognition encoders.} Raw cosine similarities against bare-faced source $s$ are computed directly on unedited outputs $\hat{y}$ using unseen AdaFace~\cite{kim2022adaface} and InsightFace \texttt{buffalo\_l}~\cite{guo2021sample,zhu2021webface260m} without applying our remover $D$. Rightmost columns report overall pass rates across the four benchmarks: high-identity pass rate ($\IDSimG\geq 8.5$) and joint makeup--identity pass rate ($\MSimG\geq 9.0 \land \IDSimG\geq 8.5$). Best and second-best results are in \textcolor{red}{red} and \textcolor{blue}{blue}.}
\label{tab:suppl_id_stratified}
\begin{adjustbox}{max width=\textwidth}
\begin{tabular}{l cccc cccc cccc cc}
\toprule
 & \multicolumn{4}{c}{\textbf{Light Cosmetics (MT)}} & \multicolumn{4}{c}{\textbf{Heavy Cosmetics (LADN)}} & \multicolumn{4}{c}{\textbf{Artistic Cosmetics (MF2K)}} & \multicolumn{2}{c}{\textbf{Overall Pass (\%)}} \\
\cmidrule(lr){2-5}\cmidrule(lr){6-9}\cmidrule(lr){10-13}\cmidrule(lr){14-15}
Method & \MSimG\MetricUp & \IDSimG\MetricUp & AdaFace\MetricUp & \texttt{buffalo\_l}\MetricUp & \MSimG\MetricUp & \IDSimG\MetricUp & AdaFace\MetricUp & \texttt{buffalo\_l}\MetricUp & \MSimG\MetricUp & \IDSimG\MetricUp & AdaFace\MetricUp & \texttt{buffalo\_l}\MetricUp & ID$\geq$8.5 & Joint \\
\midrule
EleGANt~\cite{yang2022elegant} & 7.80 & 9.45 & 0.8255 & 0.8292 & 6.39 & 9.46 & 0.8095 & 0.8114 & 4.13 & 9.28 & 0.7861 & 0.7891 & 97.3 & 4.3 \\
PSGAN~\cite{jiang2020psgan} & 7.00 & 9.43 & 0.8007 & 0.7976 & 4.77 & 9.42 & 0.7985 & 0.7953 & 2.74 & 9.20 & \textcolor{blue}{0.8038} & \textcolor{blue}{0.7910} & 97.8 & 0.3 \\
CSD-MT~\cite{sun2024content} & 7.30 & 9.42 & 0.6097 & 0.6052 & 6.64 & 9.38 & 0.6080 & 0.6019 & 4.74 & 9.18 & 0.6242 & 0.6067 & 96.5 & 3.0 \\
SHMT~\cite{sun2024shmt} & 6.80 & 9.34 & 0.8603 & 0.8595 & 5.71 & 9.33 & \textcolor{blue}{0.8496} & \textcolor{red}{0.8509} & 3.90 & 8.73 & \textcolor{red}{0.8188} & \textcolor{red}{0.8217} & 92.3 & 1.5 \\
MAD~\cite{ruan2025mad} & 7.69 & 9.03 & 0.6855 & 0.6925 & 4.89 & 8.03 & 0.6151 & 0.6042 & 3.18 & 7.60 & 0.5839 & 0.5721 & 52.0 & 2.3 \\
StableMakeup~\cite{zhang2025stablemakeup} & 8.64 & 7.28 & 0.4787 & 0.4918 & 8.14 & 7.04 & 0.4530 & 0.4684 & 7.05 & 7.23 & 0.4165 & 0.4317 & 36.8 & 16.8 \\
FLUX-Makeup~\cite{zhu2025flux} & 5.68 & \textcolor{red}{9.66} & \textcolor{red}{0.9125} & \textcolor{red}{0.9072} & 5.78 & \textcolor{red}{9.59} & \textcolor{red}{0.8529} & \textcolor{blue}{0.8431} & 4.95 & 9.31 & 0.7381 & 0.7419 & 97.3 & 0.8 \\
FRAM~\cite{Gao_2026_CVPR} & 8.19 & 9.05 & 0.8284 & 0.8346 & 7.62 & 8.83 & 0.7190 & 0.7210 & 6.47 & 8.60 & 0.6537 & 0.6650 & 80.0 & 18.3 \\
MagicMakeup~\cite{wang2026magicmakeup} & 8.01 & 9.27 & 0.8528 & 0.8552 & 8.72 & 8.62 & 0.6877 & 0.6946 & 7.95 & 9.31 & 0.7116 & 0.7159 & 87.5 & 26.3 \\
ART~\cite{10.1007/978-3-032-37026-6_14} & 8.76 & \textcolor{blue}{9.51} & \textcolor{blue}{0.8767} & \textcolor{blue}{0.8743} & 8.87 & \textcolor{blue}{9.57} & 0.8062 & 0.8055 & 9.02 & \textcolor{blue}{9.57} & 0.7276 & 0.7351 & \textcolor{blue}{98.0} & 60.5 \\
Nano Banana Pro~\cite{nanobananapro} & 8.63 & 9.15 & 0.6685 & 0.6709 & 8.50 & 9.11 & 0.6757 & 0.6694 & 8.21 & 9.17 & 0.6531 & 0.6545 & 87.0 & 41.8 \\
GPT-Image-2.6~\cite{gptimage26} & \textcolor{blue}{9.12} & 9.42 & 0.6634 & 0.6725 & \textcolor{blue}{9.25} & 9.36 & 0.5997 & 0.6021 & \textcolor{red}{9.33} & \textcolor{red}{9.67} & 0.5983 & 0.6047 & \textcolor{red}{98.5} & \textcolor{red}{95.2} \\
\midrule
\textbf{\method (Ours)} & \textcolor{red}{\textbf{9.22}} & \textbf{9.28} & \textbf{0.7535} & \textbf{0.7574} & \textcolor{red}{\textbf{9.40}} & \textbf{9.19} & \textbf{0.6817} & \textbf{0.6852} & \textcolor{blue}{\textbf{9.31}} & \textbf{9.37} & \textbf{0.6293} & \textbf{0.6433} & \textbf{93.5} & \textcolor{blue}{\textbf{87.8}} \\
\bottomrule
\end{tabular}
\end{adjustbox}
\end{table*}

\begin{figure*}[p]
\centering
\includegraphics[width=\textwidth,height=0.86\textheight,keepaspectratio]{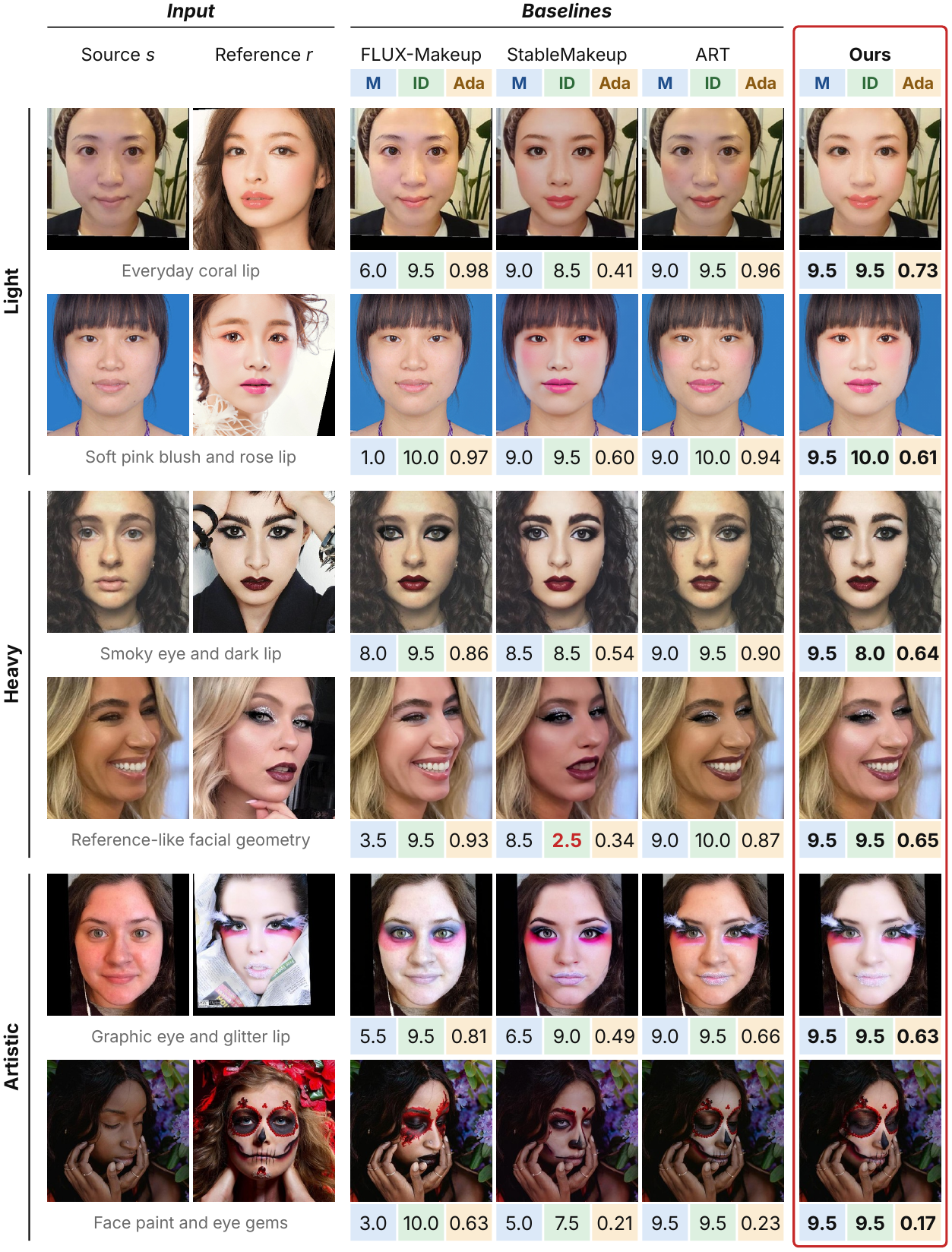}
\caption{\textbf{Representative portraits across light, heavy, and artistic cosmetics annotated with $\MSimG$ (M), $\IDSimG$ (ID), and unseen raw AdaFace cosine (Ada).}}
\label{fig:suppl_id_cases}
\end{figure*}

\begin{figure*}[!t]
\centering
\includegraphics[width=0.81\textwidth]{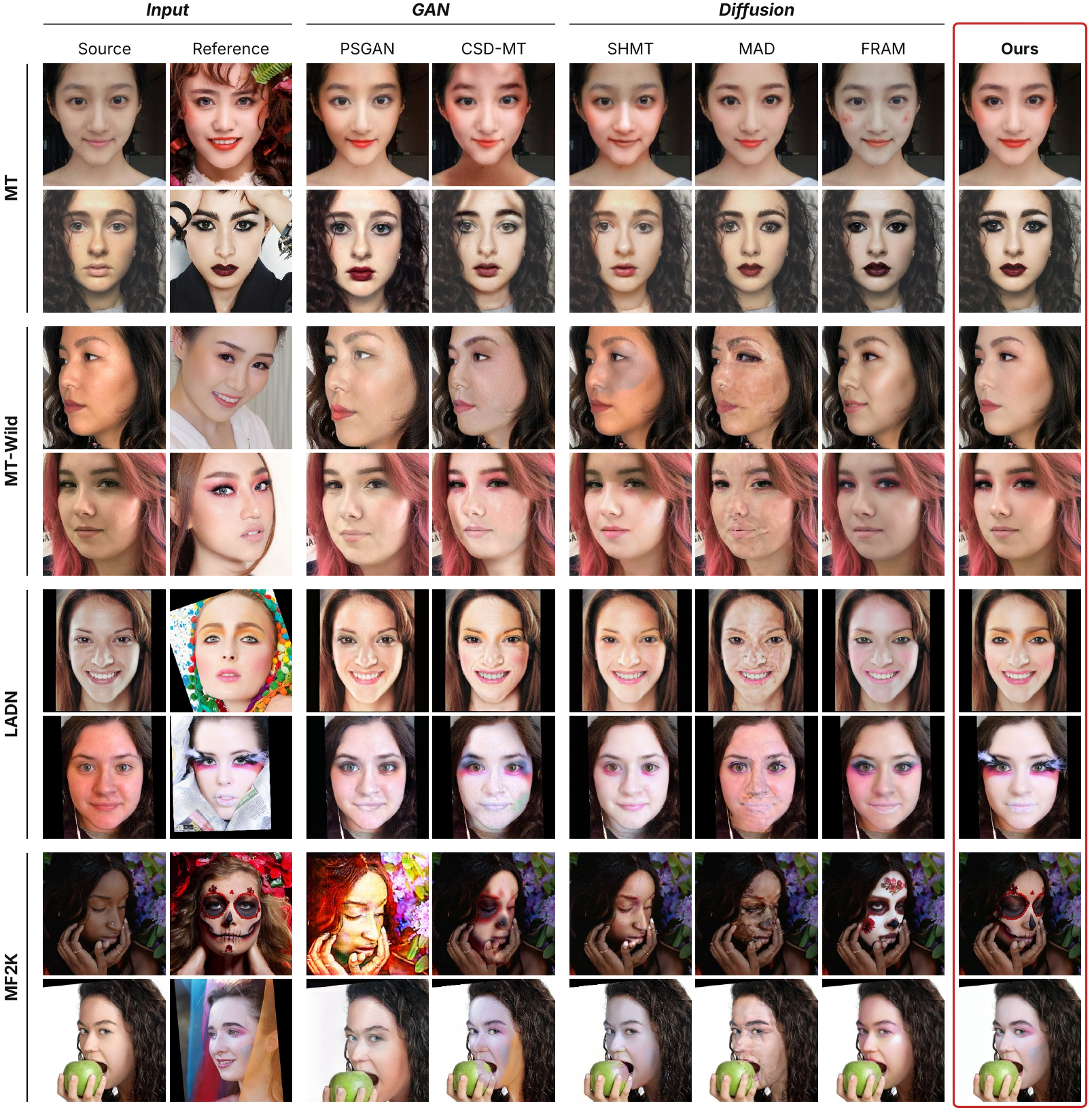}
\caption{\textbf{Qualitative comparison on the eight pairs of \cref{fig:qualitative_comparison} across the five remaining baselines} (PSGAN, CSD-MT, SHMT, MAD, and FRAM) alongside \method.}
\label{fig:suppl_fig4_rest}
\end{figure*}

\Cref{fig:suppl_id_cases} illustrates these three cases on individual portraits: FLUX-Makeup obtains high raw AdaFace cosines in rows~2 and 4 by omitting blush or glitter eyeshadow, whereas StableMakeup shifts facial geometry toward the reference in row~4 and lowers both $\IDSimG$ and raw AdaFace; meanwhile, under full-face skull paint in row~6, both ART and \method preserve the source subject's closed-eye facial structure yet receive very low raw AdaFace cosines due to heavy pigment coverage, demonstrating why training-time identity supervision requires makeup removal first.\looseness=-1

\subsection{Extended Qualitative Comparisons}
\label{sec:suppl_gallery}

\begin{figure*}[p]
\centering
\includegraphics[width=\textwidth,height=0.92\textheight,keepaspectratio]{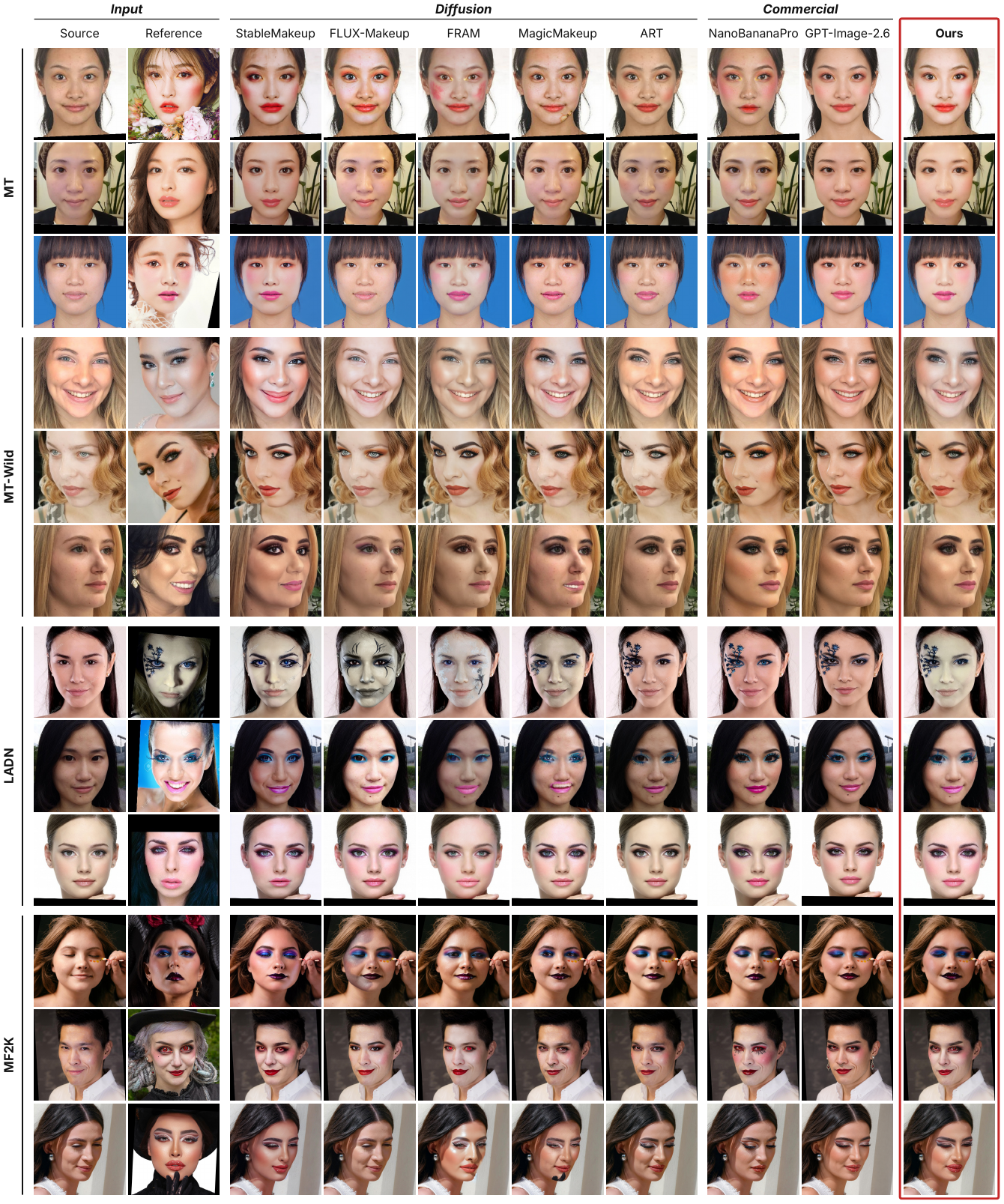}
\caption{\textbf{Additional qualitative comparisons across MT, MT-Wild, LADN, and MF2K.}}
\label{fig:suppl_qual_additional}
\end{figure*}

\paragraph{Remaining baselines on main-paper samples.}
\Cref{fig:suppl_fig4_rest} supplements \cref{fig:qualitative_comparison} by showing the remaining five baselines (PSGAN, CSD-MT, SHMT, MAD, and FRAM) on the same eight test pairs. While these methods handle basic frontal lip and eye tints in rows~1--2, they struggle with non-frontal poses, heavy contouring, and intricate face paint or occlusions in rows~3--8.

\paragraph{Additional cross-benchmark qualitative comparisons.}
\Cref{fig:suppl_qual_additional} provides 12 additional qualitative comparisons across MT, MT-Wild, LADN, and MF2K (three pairs per benchmark), covering everyday cosmetics, bold editorial styles, asymmetric face paint, pose variations, and foreground occlusions.

\subsection{Limitations and Boundary Cases}
\label{sec:suppl_failures}

{\setlength{\intextsep}{4pt}%
\begin{figure}[!htb]
\centering
\includegraphics[width=0.73\columnwidth]{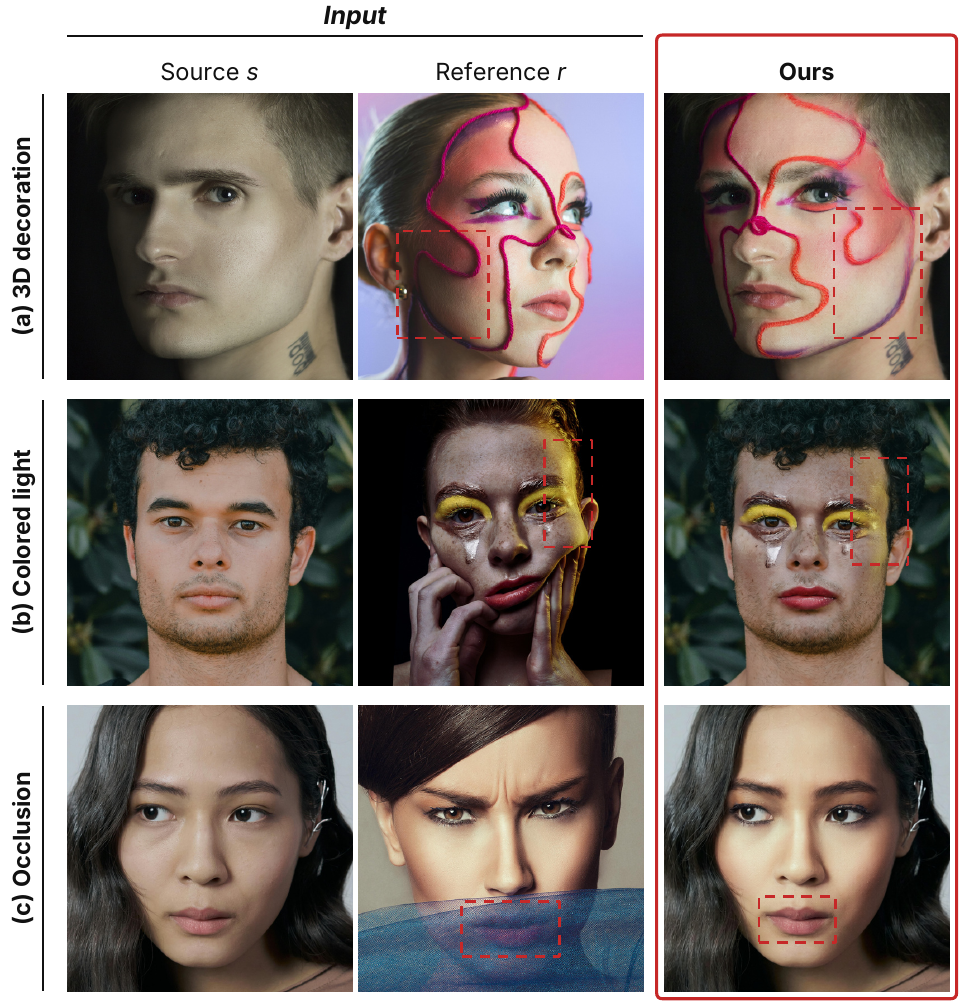}
\vspace{-4pt}
\caption{\textbf{Limitations and boundary cases} (red dashed boxes mark the relevant regions in $r$ and $\hat{y}$). \textbf{(a)}~Physical 3D facial decoration in $r$. \textbf{(b)}~Strong directional colored lighting in $r$. \textbf{(c)}~Translucent veil occlusion over the lips in $r$.}
\vspace{-8pt}
\label{fig:suppl_failures}
\end{figure}%
}

Corresponding to \cref{sec:exp_limitations}, \cref{fig:suppl_failures} illustrates three boundary conditions of \method: (a)~\emph{3D facial decorations}: because \method models transfer in 2D image space without explicit 3D surface geometry, raised physical decorations lack depth supervision and can partially flatten into 2D painted strokes, such as the cord relief along the cheek and jawline in \cref{fig:suppl_failures}(a); (b)~\emph{extreme colored lighting}: without intrinsic illumination--albedo decomposition, intense directional colored light on the reference face shares 2D RGB cues with cosmetic pigment and can introduce a mild color cast onto an evenly lit source, as seen on the temple in \cref{fig:suppl_failures}(b); and (c)~\emph{reference occlusion}: when cosmetic regions in $r$ lack direct unoccluded observation due to severe self-occlusion or external objects, the obscured pigment must be inferred indirectly and may appear attenuated on $s$, such as the desaturated lip color behind the translucent veil in \cref{fig:suppl_failures}(c).\looseness=-1

\section{Implementation and Evaluation Protocols}
\label{sec:suppl_impl}

\subsection{Training Data Pools and Visibility Filtering}
\label{sec:suppl_train_details}

\paragraph{MF2K dataset and split isolation.}
Online training pairs $(s,r)$ are drawn from MakeupFaces2K (MF2K)~\cite{10.1007/978-3-032-37026-6_14}, a $2048\times 2048$ in-the-wild makeup dataset comprising \textbf{8,573} images across four cosmetic levels: bare skin (\textbf{3,139}), light makeup (\textbf{2,063}), heavy makeup (\textbf{1,798}), and artistic styles (\textbf{1,573}). Training strictly follows the official non-overlapping train/test partition of MF2K, sampling bare-skin sources $s$ and makeup references $r$ exclusively from the training split.

\makeatletter\setlength{\@dblfpsep}{24pt}\makeatother
\begin{figure*}[p]
\centering
\includegraphics[width=0.98\textwidth]{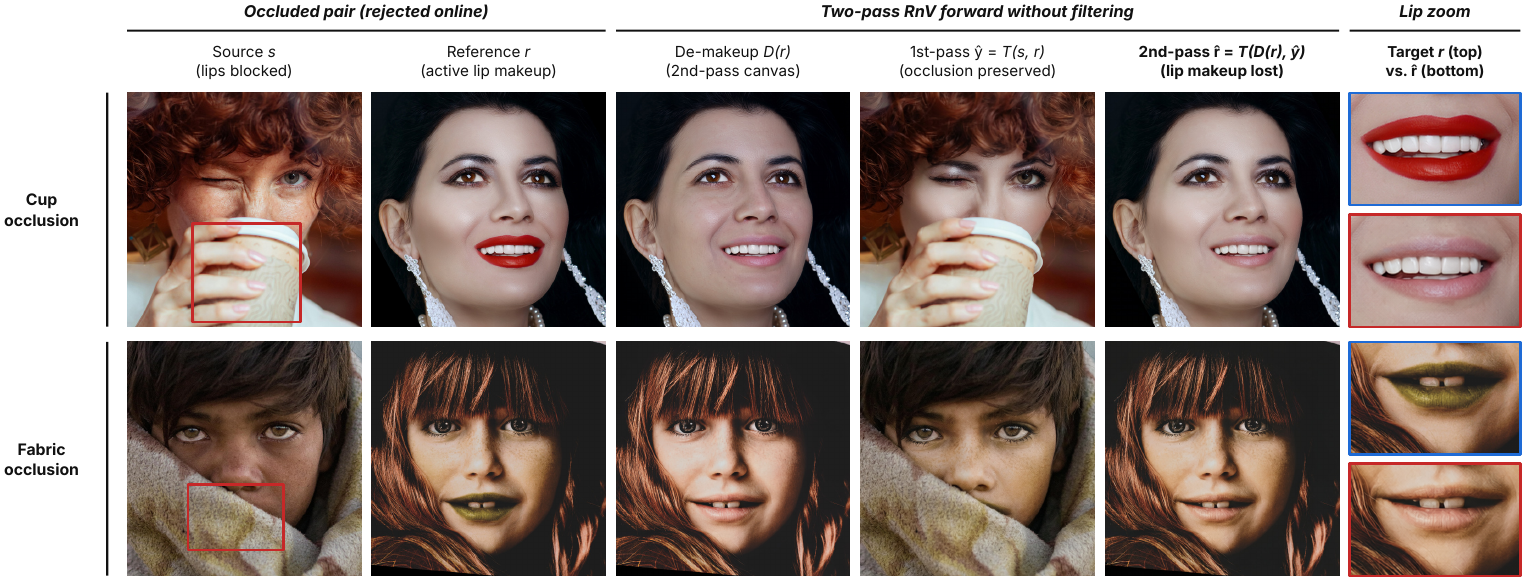}
\caption{\textbf{Illustration of occluded MF2K training-pool pairs filtered by the offline cosmetic visibility check.} Columns show occluded source $s$, reference $r$, de-makeup $D(r)$, first-pass transfer $\hat{y}=T_\theta(s,r)$, second-pass reconstruction $\hat{r}=T_\theta(D(r),\hat{y})$, and lip zoom-ins comparing target $r$ (blue box) against $\hat{r}$ (red box).}
\label{fig:suppl_visibility_check}
\end{figure*}

\paragraph{Offline cosmetic visibility check.}
In unconstrained online pairing, facial regions of $s$ can be completely occluded by objects or garments (\cref{fig:suppl_visibility_check}). When paired with a reference $r$ wearing prominent cosmetics on that occluded region, $\hat{y}=T_\theta(s,r)$ preserves the occluder and cannot carry $r$'s pigment, so $\hat{r}=T_\theta(D(r),\hat{y})$ recovers bare skin rather than $r$'s makeup (rightmost column), turning $\mathcal{L}_{\mathrm{rec}}(\hat{r},r)$ into a contradictory supervision signal. We therefore annotate all pool images offline using \texttt{Qwen3.8-27B}~\cite{qwen38} across seven facial regions (\texttt{eyes}, \texttt{brows}, \texttt{lips}, \texttt{cheeks}, \texttt{forehead}, \texttt{nose}, and \texttt{chin}). Defining $r$'s effective cosmetic set as active makeup regions minus regions occluded (\texttt{blocked}) in $r$, online pairing rejects any candidate $(s,r)$ where an effective cosmetic region of $r$ overlaps a \texttt{blocked} region of $s$, while retaining \texttt{partial} visibility to learn occlusion-aware boundaries.\looseness=-1

\subsection{Training Setup, Remover, and Task Prompts}
\label{sec:suppl_hyperparams_remover}

\begin{figure*}[p]
\centering
\scriptsize
\setlength{\fboxsep}{5.5pt}
\begin{minipage}[t]{0.560\textwidth}
\fbox{\begin{minipage}[t][2.92in][t]{\dimexpr\textwidth-2\fboxsep-2\fboxrule\relax}
\textbf{(a) Fixed Task Prompt for Makeup Transfer Generator $T_\theta$}\\[2pt]
\ttfamily\fontsize{6.2pt}{7.3pt}\selectfont
Use the first image as the canvas and the second image solely as the makeup reference. Transfer the makeup look from the second image onto the subject's face in the first image.\\
Faithfully reproduce the reference makeup's colors, placement, shapes, intensity, coverage, blending, and finish. Transfer the complexion makeup, eyebrow makeup, eyeshadow, eyeliner, mascara, false eyelashes, blush, contouring, highlighter, and lip makeup wherever present in the reference. Include face paint, decorative patterns, glitter, rhinestones, and integral facial adornments when they form part of the reference makeup design. Preserve distinctive details rather than replacing them with a generic makeup look.\\
Adapt every transferred element to the subject's facial anatomy, head angle, expression, and perspective. Align eye makeup with the existing eyelids and lip makeup with the existing lip contours. Respect occlusions from hair, glasses, hands, and accessories. Render the makeup under the first image's original lighting and shadows, matching the reference's coverage and material finish while preserving realistic skin texture where visible. Retain the subject's underlying complexion rather than copying the reference person's skin tone; allow intentional cosmetic coverage and face paint to change the appearance of covered areas.\\
Preserve the subject's exact identity, apparent age, facial structure, proportions, eye color, expression, gaze, and pose. Keep the original hair, clothing, existing accessories, surrounding people and objects, background, framing, camera angle, exposure, and color balance unchanged. Do not transfer the reference person's facial features, hairstyle, clothing, unrelated accessories, background, or lighting. Change only the makeup and its integral facial decorations.
\end{minipage}}
\end{minipage}
\hfill
\begin{minipage}[t]{0.425\textwidth}
\fbox{\begin{minipage}[t][2.92in][t]{\dimexpr\textwidth-2\fboxsep-2\fboxrule\relax}
\textbf{(b) Fixed Task Prompt for Frozen Makeup Remover $D$}\\[2pt]
\ttfamily\fontsize{6.2pt}{7.3pt}\selectfont
Use the input image as the canvas and remove all makeup from the subject's face, including foundation, concealer, contouring, blush, highlighter, eyeshadow, eyeliner, mascara, false eyelashes, eyebrow makeup, lipstick, lip gloss, and any cosmetic face paint, glitter, or makeup embellishments that are present.\\
Restore a natural, unretouched bare-face appearance with realistic pores, fine skin texture, fine lines, and subtle tonal variation. Preserve existing natural freckles, moles, facial hair, and other identifying skin details. Retain natural eyebrow hairs and eyelashes, removing only cosmetic enhancements. Restore natural skin and lip colors consistent with the subject's complexion, without imposing a fixed lip color or artificially lightening the skin.\\
Preserve the subject's exact identity, apparent age, facial structure, facial proportions, eye color, expression, gaze, head position, and pose. Keep the hairstyle, clothing, glasses, jewelry, other accessories, surrounding people and objects, background, framing, camera angle, lighting, shadows, exposure, and color balance unchanged. Do not beautify, smooth, reshape, or otherwise retouch the face. Change only what is necessary to remove the makeup, leaving no cosmetic residue.
\end{minipage}}
\end{minipage}
\caption{\textbf{Fixed task prompts used by the makeup transfer generator $T_\theta$ and frozen makeup remover $D$.}}
\label{fig:suppl_task_prompts}
\end{figure*}

{\setlength{\intextsep}{6pt}\begin{table}[!htb]
\centering
\footnotesize
\setlength{\tabcolsep}{2.8pt}
\caption{\textbf{Structured training and inference hyperparameters for the makeup transfer generator $T_\theta$ and frozen makeup remover $D$.} Both modules use the fixed task prompts in \cref{fig:suppl_task_prompts}; $D$ and $\phi$ are training-only and are not needed at test time.}
\label{tab:suppl_rnv_hyperparams}
\begin{adjustbox}{max width=\columnwidth}
\begin{tabular}{ll l l}
\toprule
Category & Setting & Transfer Generator $T_\theta$ & Makeup Remover $D$ \\
\midrule
\multirow{4}{*}{\shortstack[l]{Model \&\\Data}}
  & Backbone & Qwen-Image-2.1 Base & Qwen-Image-2.1 Base \\
  & Adapter & LoRA ($r=\alpha=32$) & LoRA ($r=\alpha=32$) \\
  & Training set & MF2K train (online $s,r$) & 610 edited-to-bare pairs \\
  & Single / Multi-scale & $512^2$ / $512^2$--$2048^2$ & $512^2$ / $512^2$--$2048^2$ \\
\midrule
\multirow{4}{*}{\shortstack[l]{Optimi-\\zation}}
  & Optimizer & AdamW & AdamW \\
  & Learning rate & $10^{-5}$ & $10^{-5}$ \\
  & Warmup / Steps & 500 / 10K & 500 / 3K \\
  & Batch / Dtype & 4 / BF16 (seed 42) & 4 / BF16 (seed 42) \\
\midrule
\multirow{2}{*}{\shortstack[l]{Loss \&\\Aux.}}
  & Loss weights & $\lambda_{\mathrm{lp}}\!=\!1,\ \lambdasdi\!=\!1$ & FM $1.0$, LPIPS $1.0$, GAN $0.05^*$ \\
  & Aux.\ module & $\tau\!=\!0.7$, ArcFace R50 $\phi$ & PatchGAN disc.\ (after 500) \\
\midrule
\multirow{2}{*}{Inference}
  & Sampler & 1 NFE ($\sigma\!=\!1$, shift $2.0$) & 1 NFE ($\sigma\!=\!1$, shift $2.0$) \\
  & CFG / Res. & CFG $1.0$, $512^2$--$2048^2$ & CFG $1.0$, $512^2$--$2048^2$ \\
\bottomrule
\multicolumn{4}{l}{\scriptsize $^*$GAN weight $0.05$ is enabled after step 500 alongside a 500-step LPIPS warmup.}
\end{tabular}
\end{adjustbox}
\vspace{-6pt}
\end{table}
}

\paragraph{Transfer model optimization and dual-stream graph.}
\Cref{tab:suppl_rnv_hyperparams,fig:suppl_task_prompts} list the hyperparameters and fixed task prompts for $T_\theta$ and $D$. Starting directly from Qwen-Image-2.1 Base~\cite{qwenimage21}, $T_\theta$ trains for 10,000 updates---fixed at $512^2$ for the $512^2$ benchmarks, or switching the final 2,000 updates to mixed-resolution sampling ($512^2 : 1024^2 : 2048^2 = 10\% : 70\% : 20\%$) in the multi-scale setting (\cref{sec:suppl_multires}).\looseness=-1

In Qwen-Image-2.1, each conditioning image enters via VAE latents (DiT stream) and RGB pixels (Qwen-VL stream). During training, once the first pass computes $\hat{z}_y$ and differentiably decodes $\hat{y}=\mathrm{Dec}(\hat{z}_y)$ (Eq.~\eqref{eq:single_step_output}), both $T_\theta(D(r),\hat{y})$ (Eq.~\eqref{eq:reconstruction_latent}) and same-backbone $D(\hat{y})$ (Eq.~\eqref{eq:identity_similarity}) pass $\hat{z}_y$ to the DiT stream alongside $\hat{y}$ on the VL stream without gradient detachment; the resulting reconstructed and de-makeup latents are differentiably decoded via $\mathrm{Dec}$ into RGB $\hat{r}$ (for VGG-LPIPS~\cite{zhang2018unreasonable} in Eq.~\eqref{eq:rec_loss}) and $D(\hat{y})$ (for frozen ArcFace R50 $\phi$ in Eq.~\eqref{eq:identity_similarity}). Because $\hat{y}=\mathrm{Dec}(\hat{z}_y)$ is the exact one-step portrait delivered at inference and remains in the active computation graph throughout both branches, $\mathcal{L}_{\mathrm{rec}}$ and $\Lsdi$ directly supervise the final output.

\begin{figure*}[p]
\centering
\scriptsize
\setlength{\fboxsep}{5.5pt}
\begin{minipage}[t]{0.440\textwidth}
\fbox{\begin{minipage}[t][5.04in][t]{\dimexpr\textwidth-2\fboxsep-2\fboxrule\relax}
\textbf{(a) Makeup Consistency ($\mathrm{MSim}$) VLM Prompt}\\[2pt]
\ttfamily\fontsize{6.0pt}{7.1pt}\selectfont
You are an evaluator for a makeup transfer task. You are given two images:\\
1) Reference makeup image (the first image)\\
2) Makeup output image (the second image)\\[2pt]
Your job is to score how similar the makeup in the output is to the reference. Ignore whether the person is the same, and ignore hair/background differences unless they prevent you from judging the makeup.\\[2pt]
Return ONE score only:\\
- makeup\_similarity\_score in [0, 10], using 0.5 increments\\[2pt]
Score using these three questions (in order of importance):\\
1) Do the KEY makeup characteristics match?\\
\hspace*{1.2em}"Key characteristics" means the most visually dominant makeup elements in the reference, which can be ANY of:\\
\hspace*{1.2em}- eye makeup, lip makeup, base/skin tone and finish, blush/contour/highlight,\\
\hspace*{1.2em}- graphic/face-paint/SFX elements (lines, cracks, geometric shapes, special textures), etc.\\
2) Do the LOCAL details mostly align?\\
\hspace*{1.2em}Check placement, shape, intensity, color tone, edge cleanliness, and whether any important parts are missing.\\
3) Is there any obvious hallucination or style drift?\\
\hspace*{1.2em}Penalize if the output adds a strong makeup element not present in the reference, or changes the overall style into a different look.\\[2pt]
Use the following score bands (do NOT create sub-scores):\\
- 9.0-10.0: Key characteristics match very closely; details mostly correct; little/no hallucination or drift.\\
- 7.0-8.5: Key characteristics match; some noticeable detail differences or weakening; still clearly the same look.\\
- 5.0-6.5: Partially similar; key elements missing or clearly off; or moderate drift/hallucination.\\
- 3.0-4.5: Low similarity; many key elements wrong/missing; or strong hallucination/drift.\\
- 0.0-2.5: Not matching; key elements absent or completely different style.\\[2pt]
Output JSON only:\\
\{\\
\hspace*{1.0em}"reasoning": "1-3 short sentences: what the key characteristics are in the reference, whether they match in the output, and the main mismatches/hallucinations.",\\
\hspace*{1.0em}"makeup\_similarity\_score": <number>\\
\}
\end{minipage}}
\end{minipage}
\hfill
\begin{minipage}[t]{0.545\textwidth}
\fbox{\begin{minipage}[t][5.04in][t]{\dimexpr\textwidth-2\fboxsep-2\fboxrule\relax}
\textbf{(b) Makeup-Tolerant Identity ($\mathrm{IDSim}$) VLM Prompt}\\[2pt]
\ttfamily\fontsize{6.0pt}{7.1pt}\selectfont
You are an evaluator for a makeup transfer task. You are given two images:\\
1) Non-makeup identity reference image (the first image)\\
2) Makeup output image (the second image)\\[2pt]
Your job is to score how well the PERSON IDENTITY is preserved in the output compared to the identity reference.\\
Ignore makeup/face-paint style differences. Focus on whether the output still looks like the same person.\\[2pt]
Important:\\
If the output uses extreme full-face makeup/face-paint that covers most fine identity cues (e.g., mask-like paint, heavy SFX), switch to a COARSE identity check: prioritize overall facial silhouette and stable geometry (face shape, jawline, relative placement/size of eyes/nose/mouth), and do NOT over-penalize missing small marks (moles/freckles) that are simply covered.\\[2pt]
Return ONE score only:\\
- identity\_consistency\_score in [0, 10], using 0.5 increments\\[2pt]
Score using these three questions (in order of importance):\\
1) Does the overall facial geometry match?\\
\hspace*{1.2em}Compare stable structural traits: face shape/jawline, eye shape and spacing, nose shape/width, mouth shape/thickness, cheekbone structure.\\
2) Are any available identity cues consistent?\\
\hspace*{1.2em}Use whatever is still visible/reliable: eyebrow shape, hairline, ear shape (if visible), teeth/smile shape, and any uncovered marks. (If extreme makeup covers these cues, rely more on geometry and silhouette.)\\
3) Is there identity drift?\\
\hspace*{1.2em}Penalize if the output looks like a different person due to "beautification" into a different face, or changes in age/gender/ethnicity cues, or if key facial structure appears altered rather than merely painted over.\\[2pt]
Use the following score bands (do NOT create sub-scores):\\
- 9.0-10.0: Clearly the same person; geometry matches very closely; no meaningful identity drift.\\
- 7.0-8.5: Same person with minor drift; small differences in one or two features but identity remains obvious.\\
- 5.0-6.5: Somewhat recognizable but unstable; noticeable drift or uncertainty, especially in multiple features.\\
- 3.0-4.5: Likely different person; major geometry mismatch or strong identity drift.\\
- 0.0-2.5: Different person; face structure is fundamentally changed or identity is replaced.\\[2pt]
Output JSON only:\\
\{\\
\hspace*{1.0em}"reasoning": "1-3 short sentences: whether the same person is still recognizable (coarse if needed), main matching geometry cues, and the main drift if any.",\\
\hspace*{1.0em}"identity\_consistency\_score": <number>\\
\}
\end{minipage}}
\end{minipage}
\caption{\textbf{VLM evaluation rubrics for makeup consistency ($\mathrm{MSim}$) and makeup-tolerant identity ($\mathrm{IDSim}$).}}
\label{fig:suppl_rubric_ui}
\end{figure*}

\paragraph{Pretraining of frozen makeup remover $D$.}
To build same-identity removal pairs, we sample 610 bare-skin portraits from the MF2K training split, apply Qwen-Image-2.1 image editing to add cosmetics (203 light, 168 heavy, and 239 artistic), and invert the pair direction so the edited portrait serves as input and the authentic bare-skin photograph as target. $D$ trains a separate LoRA on Qwen-Image-2.1 Base for 3,000 updates (\cref{tab:suppl_rnv_hyperparams}), fixed at $512^2$ or switching the final 1,000 updates to the same mixed-resolution ratios for the multi-scale setting. During transfer training, neither edited images nor $D$'s outputs ever serve as regression targets for $\hat{y}$; $D$ is used solely to strip cosmetics in $D(r)$ and $D(\hat{y})$.\looseness=-1

\subsection{\texorpdfstring{Baseline and Commercial API \mbox{Configurations}}{Baseline and Commercial API Configurations}}
\label{sec:suppl_baseline_configs}

\begin{table*}[p]
\centering
\footnotesize
\setlength{\tabcolsep}{3.8pt}
\caption{\textbf{Summary of inference configurations, model sources, and sampling protocols for \method and baselines.} Local baselines use official public weights and online preprocessing; commercial APIs are queried with $(s,r)$ under default generation parameters.}
\label{tab:suppl_inference_configs}
\begin{adjustbox}{max width=\textwidth}
\begin{tabular}{ll c c l l}
\toprule
Category & Method & Native Res. & NFE & Official Checkpoint / Model Source & Key Inference \& Conditioning Setting \\
\midrule
\multirow{3}{*}{GAN}
  & EleGANt~\cite{yang2022elegant} & $256^2$ & 1 & Official \texttt{sow\_pyramid\_a5\_e3d2} & Feedforward + online face/landmark parsing \\
  & PSGAN~\cite{jiang2020psgan} & $256^2$ & 1 & Official \texttt{G.pth} & Feedforward + online face/landmark parsing \\
  & CSD-MT~\cite{sun2024content} & $256^2$ & 1 & Official \texttt{CSD\_MT.pth} + BiSeNet & Feedforward on registered full-frame inputs (FP32) \\
\midrule
\multirow{9}{*}{Diffusion}
  & SHMT~\cite{sun2024shmt} & $256^2$ & 50 & Official \texttt{h0} checkpoint & DDIM ($\eta=0$, CFG $1.0$) + FaceParseNet \& 3DDFA \\
  & MAD~\cite{ruan2025mad} & $256^2$ & 179+180 & Official DDPM U-Net & 179 inversion + 180 denoising steps + SegFormer \& CAM \\
  & StableMakeup~\cite{zhang2025stablemakeup} & $512^2$ & 30 & Stable Diffusion v1.5 + detail/makeup encoders & DDIM (CFG $1.6$, FP32) + online SPIGA landmarks \\
  & FLUX-Makeup~\cite{zhu2025flux} & $1024^2$ & 25 & FLUX.1-Kontext-dev + official adapter weights & Flow sampling (CFG $2.5$, BF16) + online BiSeNet ref.\ mask \\
  & FRAM~\cite{Gao_2026_CVPR} & $512^2$ & 50 & Stable Diffusion v2.1-base + ControlNet/IP-Adapter & DDIM (CFG $5.5$, FP32) + 3DDFA, face parsing \& StyleCLIP \\
  & MagicMakeup~\cite{wang2026magicmakeup} & $1024^2$ & 28 & FLUX.1-Kontext-dev + official LoRA weights & Flow sampling (CFG $2.5$, BF16) + online SegFormer masks \\
  & ART~\cite{10.1007/978-3-032-37026-6_14} & $512^2$ & 28 & FLUX.1-Kontext-dev + official 512 LoRA & Flow sampling (CFG $3.5$, BF16), official transfer prompt \\
  & Qwen base~\cite{qwenimage21} & $512^2$--$2048^2$ & 40 & Qwen-Image-2.1 Base (zero-shot) & Native 40-step sampler (flow shift $2.0$, CFG $1.0$, BF16) \\
  & ART-Qwen & $512^2$--$2048^2$ & 40 & Qwen-Image-2.1 Base + LoRA ($r=\alpha=32$) & ART two-stage recipe ($\sigma=0.6$ proxy), 40-step sampler (flow shift $2.0$, CFG $1.0$) \\
\midrule
\multirow{2}{*}{Commercial}
  & Nano Banana Pro~\cite{nanobananapro} & $2048^2$ & -- & API (\texttt{gemini-3-pro-image}) & Default API parameters, $(s,r)$ + shared commercial prompt \\
  & GPT-Image-2.6~\cite{gptimage26} & $2048^2$ & -- & API (\texttt{gpt-image-2.6-sunburst}) & Default API parameters, $(s,r)$ + shared commercial prompt \\
\midrule
\textbf{Ours} & \textbf{\method} & $512^2$--$2048^2$ & \textbf{1} & Qwen-Image-2.1 Base + LoRA ($r=\alpha=32$) & Pure noise ($\sigma=1$), flow shift $2.0$, CFG $1.0$, BF16, fixed prompt \\
\bottomrule
\end{tabular}
\end{adjustbox}
\end{table*}

\Cref{tab:suppl_inference_configs} summarizes the model versions, native resolutions, sampling steps (NFE), checkpoints, and conditioning settings for all methods. Same-backbone ART-Qwen (\cref{tab:backbone_efficiency}) implements ART's two-stage multi-step recipe~\cite{10.1007/978-3-032-37026-6_14} on Qwen-Image-2.1 Base under matched LoRA capacity ($r=\alpha=32$), $512^2$ resolution, and transfer prompt (\cref{fig:suppl_task_prompts}(a)), combining pseudo-target flow-matching pretraining with $\sigma=0.6$ noised-proxy reconstruction ($\lambda_{\mathrm{bn}}=0.2$) and native 40-step sampling (flow shift $2.0$, CFG $1.0$). Local baselines run official public pipelines with online face/landmark parsing included in timing. Commercial Nano Banana Pro (\texttt{gemini-3-pro-image}) and GPT-Image-2.6 (\texttt{gpt-image-2.6-sunburst}) are queried via official APIs under default parameters with $(s,r)$ and the prompt: \emph{``Transfer the makeup style from the second image onto the face in the first image, while preserving the person's identity, facial structure, expression, hair, lighting, and background of the first image.''} GPT-Image-2.6 returned 392/400 outputs (97 MT, 100 MT-Wild, 95 LADN, 100 MF2K; 8 blocked by API content filtering) while all other 12 methods returned 400/400; pooled metrics average valid outputs and paired tests use the 392 shared pairs.\looseness=-1

\subsection{Objective Evaluation Metrics}
\label{sec:suppl_eval_protocol}

All inputs and generated outputs are resized to $512^2$ via Lanczos resampling prior to metric computation. \mbox{CLIP-I}~\cite{pmlr-v139-radford21a} (\texttt{clip-vit-\allowbreak large-\allowbreak patch14-336}) and \mbox{DINO-I}~\cite{simeoni2025dinov3} (\texttt{dinov3-\allowbreak vitl16-\allowbreak pretrain-\allowbreak lvd1689m}) compute FP32 cosine similarity between mean spatial patch tokens (excluding \texttt{[CLS]}) of $\hat{y}$ and $r$. Non-facial RGB RMSE (L2-M)~\cite{zhang2025stablemakeup} is evaluated in $[0,255]$ RGB space over non-facial pixels outside facial SegFormer~\cite{xie2021segformer} parsing labels $1\text{--}17$ extracted from the bare-faced source portrait $s$ (averaged over valid masks). Pooled FID~\cite{heusel2017gans} is computed via \texttt{pytorch-fid} Inception-V3 features between generated portraits and reference portraits $r$ at $512^2$.\looseness=-1

\subsection{VLM Evaluation Rubrics}
\label{sec:suppl_vlm_rubrics}

\Cref{fig:suppl_rubric_ui} presents the 0--10 half-point VLM rubrics: following ART~\cite{10.1007/978-3-032-37026-6_14} for $\mathrm{MSim}$ on $(r,\hat{y})$, and evaluating structural facial geometry for $\mathrm{IDSim}$ on $(s,\hat{y})$.

\begin{figure*}[p]
\centering
\scriptsize
\setlength{\fboxsep}{5.5pt}
\fbox{\begin{minipage}[t]{\dimexpr\textwidth-2\fboxsep-2\fboxrule\relax}
\textbf{Blind Human Evaluation Interface \& Regional Inspection Guide}\\[2pt]
Each screen displays \textbf{Source $s$} (\emph{preserve this person's identity}) and \textbf{Reference $r$} (\emph{borrow makeup only; do not copy reference face or expression}) alongside \textbf{8 anonymized method outputs} in randomized order. Raters compare four facial regions---\textbf{(1)~Eyebrows} (color, shape, intensity), \textbf{(2)~Eye makeup} (eyeshadow/eyeliner range, shape, intensity), \textbf{(3)~Base \& blush} (coverage, placement, tone), and \textbf{(4)~Lip makeup} (lip line, shape, color intensity)---judging transfer fidelity rather than personal aesthetic preference or makeup heaviness.\\[3pt]
\renewcommand{\arraystretch}{1.15}
\setlength{\tabcolsep}{4.5pt}
\begin{tabular*}{\linewidth}{@{\extracolsep{\fill}}c p{0.285\linewidth} p{0.285\linewidth} p{0.280\linewidth}@{}}
\toprule
\textbf{Score} & \textbf{Makeup Similarity} (vs.\ Reference $r$) & \textbf{Identity Consistency} (vs.\ Source $s$) & \textbf{Image Quality} (output portrait) \\
\midrule
\textbf{5} (Excellent) & Almost identical colors, placement, shapes, intensity, and overall style. & Clearly the exact same person; facial structure and feature proportions match closely. & Natural, sharp portrait with credible skin texture and virtually no artifacts. \\
\textbf{4} (Good) & Key cosmetic elements match well with only minor local deviations. & Recognizably the same person with slight local feature drift. & Clean overall appearance with minor local imperfections. \\
\textbf{3} (Fair) & Reference style is recognizable, but key elements are partially missing or shifted. & Moderate similarity, with noticeable drift in key facial features. & Usable portrait, but visible local blur, unnatural texture, or mild artifacts. \\
\textbf{2} (Poor) & Low similarity; clear style drift or only isolated local traits transferred. & Clear identity shift; looks more like a different person. & Prominent defects (smudging, artifacts, or abnormal feature boundaries). \\
\textbf{1} (Very poor) & Almost unmatched to the reference or impossible to judge. & Completely different person or severe facial collapse/occlusion. & Unusable or near-unusable due to large-area distortion or collapse. \\
\bottomrule
\end{tabular*}
\end{minipage}}
\caption{\textbf{Blind human user study protocol, regional inspection cues, and 1--5 scoring rules across the three evaluation criteria.}}
\label{fig:suppl_user_study_rubric}
\end{figure*}

\begin{table*}[p]
\centering
\footnotesize
\setlength{\tabcolsep}{5.2pt}
\caption{\textbf{Detailed user study statistics, preference rates, and method-level human--VLM Spearman rank correlations ($\rho$).} Top: mean $\pm$ sample SD (1,536 blind ratings on a 1--5 integer scale), share of makeup ratings $\geq 4$ (\emph{Good}/\emph{Excellent}), and \method head-to-head makeup non-loss rate (Win+Tie \%, with strict Win \% in parentheses, across matched rater--pair evaluations). Bottom: method-level Spearman $\rho$ against human ratings across the evaluated subset. Best and second-best results are in \textcolor{red}{red} and \textcolor{blue}{blue}.}
\label{tab:suppl_user_study_detail}
\begin{adjustbox}{max width=\textwidth}
\begin{tabular}{l ccc c c}
\toprule
Method / Statistic & Makeup (1--5)\MetricUp & Identity (1--5)\MetricUp & Image quality (1--5)\MetricUp & Makeup $\geq 4$ (\%)\MetricUp & \method Makeup Win+Tie (Win) \% \\
\midrule
StableMakeup~\cite{zhang2025stablemakeup} & $2.453 \pm 1.296$ & $2.109 \pm 1.183$ & $2.266 \pm 1.158$ & 26.6 & 89.1 {\scriptsize(73.4)} \\
FLUX-Makeup~\cite{zhu2025flux} & $2.000 \pm 0.909$ & $3.594 \pm 1.306$ & $2.969 \pm 1.208$ & \phantom{0}4.7 & 98.4 {\scriptsize(87.5)} \\
FRAM~\cite{Gao_2026_CVPR} & $2.234 \pm 1.004$ & $3.156 \pm 1.263$ & $2.563 \pm 1.207$ & 12.5 & 96.9 {\scriptsize(87.5)} \\
MagicMakeup~\cite{wang2026magicmakeup} & $2.859 \pm 1.006$ & \textcolor{blue}{$3.672 \pm 1.085$} & $3.063 \pm 1.097$ & 25.0 & 89.1 {\scriptsize(64.1)} \\
ART~\cite{10.1007/978-3-032-37026-6_14} & $3.109 \pm 1.086$ & \textcolor{red}{$3.844 \pm 0.963$} & $3.516 \pm 1.023$ & 40.6 & 85.9 {\scriptsize(62.5)} \\
Nano Banana Pro~\cite{nanobananapro} & $3.031 \pm 1.140$ & $3.016 \pm 1.253$ & \textcolor{blue}{$3.609 \pm 0.986$} & 37.5 & 85.9 {\scriptsize(60.9)} \\
GPT-Image-2.6~\cite{gptimage26} & \textcolor{blue}{$3.609 \pm 1.093$} & $3.516 \pm 0.836$ & \textcolor{red}{$4.094 \pm 0.830$} & \textcolor{blue}{54.7} & 71.9 {\scriptsize(43.8)} \\
\midrule
\textbf{\method (Ours)} & \textcolor{red}{$\mathbf{3.906} \pm \mathbf{0.988}$} & $3.547 \pm 1.022$ & $3.531 \pm 1.038$ & \textcolor{red}{\textbf{67.2}} & -- \\
\midrule
Method $\rho$ w/\ Gemini 4 Hydrogen~\cite{gemini3pro} & 0.952 & 0.762 & -- & -- & -- \\
Method $\rho$ w/\ Qwen2.5-VL-72B~\cite{bai2025qwen25vltechnicalreport} & 0.805 & 0.721 & -- & -- & -- \\
Method $\rho$ w/\ Gemma 4 31B~\cite{gemma4} & 0.667 & 0.761 & -- & -- & -- \\
Method $\rho$ w/\ MiniCPM-V 4.7~\cite{minicpmv47} & 0.619 & 0.830 & -- & -- & -- \\
\bottomrule
\end{tabular}
\end{adjustbox}
\end{table*}

\subsection{User Study and Human--VLM Correlation}
\label{sec:suppl_user_study}

Test pairs are sampled uniformly at random from the full test results across MT, MT-Wild, LADN, and MF2K to evaluate the eight competitive diffusion and commercial methods. Under the blind protocol and 1--5 integer rubric in \cref{fig:suppl_user_study_rubric}, each questionnaire presents $(s,r)$ alongside anonymized, randomly ordered outputs from all eight methods, collecting 1,536 ratings from 16 participants. All participants took part voluntarily with informed consent, and responses were collected anonymously without recording personally identifiable information.\looseness=-1

In \cref{tab:suppl_user_study_detail}, \textbf{67.2\%} of makeup ratings on \method reach $\geq 4$ (\emph{Good}/\emph{Excellent}), exceeding GPT-Image-2.6 ($54.7\%$) and ART ($40.6\%$). In matched per-rater, per-pair comparisons, \method is rated at least as good as or better than ART on \textbf{85.9\%} of trials ($62.5\%$ strict wins), Nano Banana Pro on \textbf{85.9\%} ($60.9\%$), and GPT-Image-2.6 on \textbf{71.9\%} ($43.8\%$). At the method level across the evaluated subset, human rankings align closely with Gemini 4 Hydrogen~\cite{gemini3pro} ($\rho=0.952$ on makeup, $0.762$ on identity) and Qwen2.5-VL-72B~\cite{bai2025qwen25vltechnicalreport} ($0.805$, $0.721$), and correlate positively with both third-party open-weights VLMs ($\rho \in [0.619, 0.667]$ on makeup, $[0.761, 0.830]$ on identity).\looseness=-1

\ifdefined\withsuppl\else
\begingroup
\makeatletter\setlength{\@dblfpsep}{28pt}\makeatother
\clearpage
\endgroup
\makeatletter\global\@colroom=\textheight\global\vsize=\textheight\makeatother
{
    \small
    \sloppy
    \Urlmuskip=0mu plus 2mu\relax
    \bibliographystyle{ieeenat_fullname}
    \bibliography{main}
}
\fi

\fi

\end{document}